\documentclass[11pt]{article}
\usepackage{pace_preprint}
\usepackage{times}
\usepackage{latexsym}
\usepackage[T1]{fontenc}
\usepackage[utf8]{inputenc}
\usepackage{microtype}
\usepackage{inconsolata}
\usepackage{hyperref}
\hypersetup{
    colorlinks=true,
    allcolors=blue!60!black
}

\usepackage{amsmath,amsfonts,bm}

\usepackage{graphicx}
\usepackage{subcaption}
\usepackage{amssymb}
\usepackage{booktabs}
\usepackage{float}
\usepackage{placeins}
\usepackage[most]{tcolorbox}
\tcbuselibrary{skins,breakable}
\usepackage{enumitem}
\usepackage{array}
\usepackage{tabularx}
\usepackage{multirow}

\newtcolorbox{promptbox}[2][]{
  enhanced, breakable,
  colback=gray!4,
  colframe=black!70,
  colbacktitle=black!70,
  coltitle=white,
  fonttitle=\bfseries\normalsize,
  fontupper=\normalsize,
  title={#2},
  left=8pt, right=8pt, top=5pt, bottom=5pt,
  arc=1.5pt, boxrule=0.5pt,
  boxsep=2pt,
  titlerule=0pt,
  toptitle=4pt, bottomtitle=4pt,
  #1
}

\newtcolorbox{casebox}[2][]{
  enhanced, breakable,
  colback=blue!5,
  colframe=blue!45!black,
  colbacktitle=blue!45!black,
  coltitle=white,
  fonttitle=\bfseries\normalsize,
  fontupper=\normalsize,
  title={#2},
  left=8pt, right=8pt, top=5pt, bottom=5pt,
  arc=1.5pt, boxrule=0.5pt,
  boxsep=2pt,
  titlerule=0pt,
  toptitle=4pt, bottomtitle=4pt,
  #1
}

\newcommand{\caseitem}[1]{%
  \par\vspace{4pt}%
  \noindent{\normalsize\bfseries #1}%
  \par\nobreak\vspace{0pt}%
}

\usepackage{xcolor}
\definecolor{revisionblue}{RGB}{0,92,160}

\usepackage{booktabs}
\usepackage{graphicx}
\usepackage{amssymb}

\definecolor{pacegreen}{RGB}{0,135,50}
\definecolor{pacegray}{RGB}{242,242,242}

\newcommand{\yes}{\textcolor{pacegreen}{\checkmark}}
\newcommand{\no}{\textcolor{gray}{--}}
\newcommand{\partialyes}{Partial}

\title{Do LLMs Fail for the Same Reason? Diagnosing Reasoning Weaknesses Through Physics}

\author{
  Leyi Tang\textsuperscript{1,2},
  Peipei Yang\textsuperscript{3},
  Peijie Wang\textsuperscript{3},
  Yonghao Sheng\textsuperscript{2},
  Ziqi Wang\textsuperscript{2},
  Junge Zhang\textsuperscript{2,}\thanks{Corresponding author: jgzhang@nlpr.ia.ac.cn}\\[4pt]
  \normalfont\textsuperscript{1}School of Advanced Interdisciplinary Sciences, University of Chinese Academy of Sciences \\
  \normalfont\textsuperscript{2}The Key Laboratory of Cognition and Decision Intelligence for Complex Systems, \\
  \normalfont Institute of Automation, Chinese Academy of Sciences \\
  \normalfont\textsuperscript{3}The State Key Laboratory of Multimodal Artificial Intelligence Systems,\\
  \normalfont Institute of Automation, Chinese Academy of Sciences
}

\begin{document}

\maketitle

{\centering\small\textbf{Code and Data:} \url{https://github.com/TLY2025/PACE}\par}
\begin{abstract}
When large language models (LLMs) fail on a problem, what does this tell us about their reasoning weaknesses? A model may fail initially but solve the same problem correctly in later attempts. It may also fail on a related problem for a different reason. Physics offers a natural setting for this investigation, combining diverse reasoning challenges with scientific constraints for validation. We introduce \textsc{Pace} (\textbf{P}robe-based \textbf{A}ssessment and \textbf{C}haracterization of \textbf{E}rrors), which audits failures, constructs scientifically validated test problems (probes) targeting specific reasoning errors, and examines whether these errors recur across repeated evaluations. In our atomic-physics evaluation, when a model fails a probe at least once, the original error fully recurs in only 56.4\% of cases. Even matching error categories do not guarantee full recurrence. Problems generated from GPT's failures are similarly challenging for GPT and Kimi, yet the original reasoning errors recur fully in 67.6\% and 48.7\% of their failed cases, respectively. Across models, most errors involve judging when formulas apply, interpreting physical concepts, or recognizing implicit assumptions rather than performing calculations, although their relative frequencies differ. Supported by expert assessments and robustness analyses, these findings help identify weaknesses to target in evaluation and training.
\end{abstract}

\section{Introduction}
\label{sec:intro}

Large language models (LLMs) have shown growing capabilities in scientific reasoning, particularly in physics, which requires both physical knowledge and multi-step reasoning \citep{rein2024gpqa, xu2025ugphysics, he2024olympiadbench, qiu2025phybench}. To characterize these capabilities, evaluation has expanded beyond static benchmarks toward dynamic and automatically generated tests \citep{nie2020adversarial, kiela2021dynabench, zhu2024dyval, zhang2024darg, mirzadeh2025gsmsymbolic}. More recently, failure-driven approaches have used observed model errors to guide subsequent test generation \citep{chen2026stresseval, wang2025benchmarkselfevolving, brown2025taskelicitation, huang2026probellm}. Moving from observing model failures to understanding reasoning weaknesses is a central goal of these approaches. In this context, we ask a fundamental question: \textbf{\textit{What can observed failures reveal about recurring reasoning weaknesses?}}

Answering this question requires examining both outcomes and reasoning. A model may answer a previously failed problem correctly on subsequent attempts \citep{chen2024twofailures, he2025answerinstability}. When a model fails repeatedly, it may make different reasoning errors across attempts or related problems. Even errors within the same category may involve different reasoning steps or physical assumptions. Diagnosing reasoning weaknesses therefore requires examining how consistently models fail and which specific reasoning errors recur across evaluations.

\begin{figure}[!htbp]
\centering
\includegraphics[width=\textwidth, trim=0 20 0 18, clip]{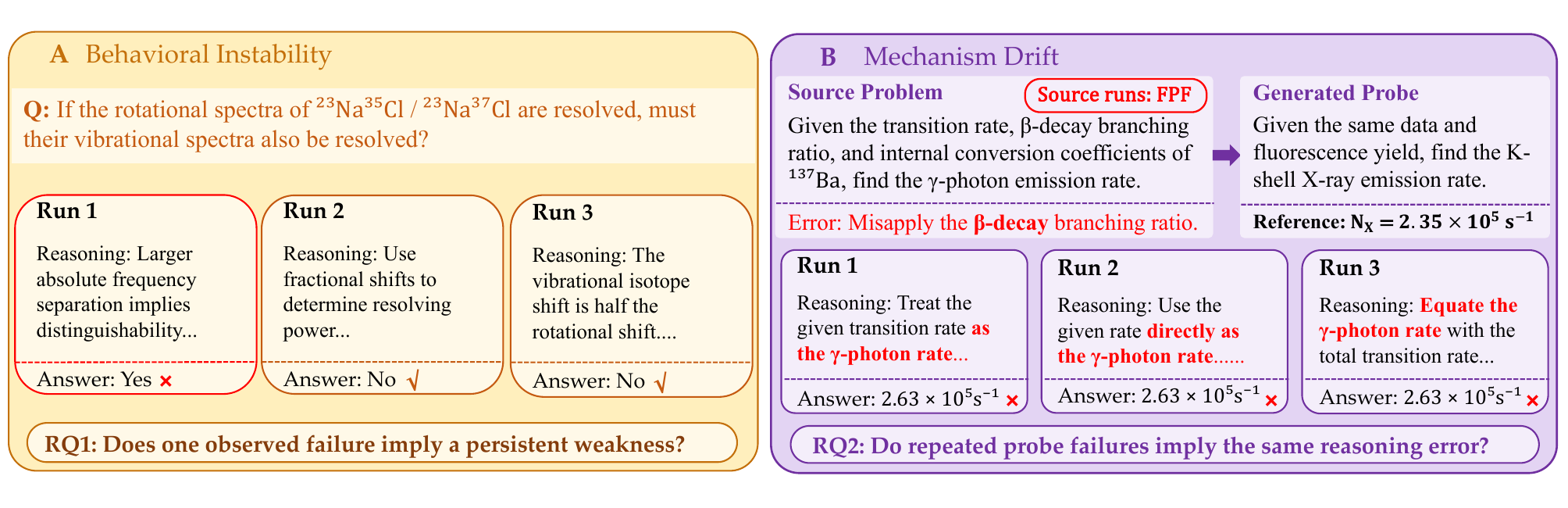}
\caption{
Two challenges in diagnosing reasoning weaknesses:
(A) a model may answer a previously failed problem correctly;
(B) a model may repeatedly fail on a related problem without making the original reasoning error.
Red highlights mark decisive reasoning errors.
Problem statements and reasoning excerpts are condensed for illustration.
}
\label{fig:hierarchy}
\end{figure}

Physics offers a valuable setting for studying reasoning weaknesses because errors can arise from physical modeling, formula selection and application, or mathematical reasoning. Physical and mathematical constraints also allow us to validate diagnostic probes. Figure~\ref{fig:hierarchy} illustrates why failure outcomes alone are insufficient for diagnosis.

To address this question, we introduce \textbf{\textsc{Pace}} (Probe-based Assessment and Characterization of Errors), a physics-grounded diagnostic framework that examines three questions: whether models fail, whether they fail consistently across repeated evaluations, and whether they make the same specific reasoning error on related problems. These questions correspond to three types of failure evidence: \textbf{observed, stable, and attributable}, respectively. \textsc{Pace} identifies confirmed reasoning errors in initially failed problems, summarizes these errors and their triggering conditions in structured representations called Difficulty Cards, and constructs scientifically validated probes to test whether the same errors recur.

We apply \textsc{Pace} to three frontier reasoning models across three physics subfields, with additional validation on an independent physics benchmark. Of 471 cases marked as incorrect by existing benchmarks in the cross-domain evaluation, only 99 (21.0\%) are confirmed as model failures after auditing. Our results further show that repeated failure and agreement in error categories do not necessarily indicate recurrence of the same reasoning error. Across models, errors concentrate in formula applicability, physical concepts, and assumptions rather than calculation. Yet models exhibit distinct error distributions, and even similar failure rates can conceal differences in how often specific errors recur. Recurrence also varies across problem forms. These findings provide a basis for targeted reasoning evaluation and model improvement.

Our main contributions are:
\begin{enumerate}[itemsep=0pt,parsep=0pt,topsep=0pt,partopsep=0pt]
    \item \textbf{A new evaluation objective.}
    We shift failure-driven evaluation from identifying repeated failures to diagnosing reasoning weaknesses by examining whether specific reasoning errors recur.

    \item \textbf{Methodological framework.}
    We introduce \textsc{Pace}, which audits observed failures, constructs scientifically validated probes, and examines whether the original reasoning errors recur. We release a diagnostic SKILL package and PACE-Bench for reuse.

    \item \textbf{Empirical findings.}
    We reveal shared reasoning bottlenecks and distinct error recurrence patterns, showing that persistent failures, similar failure rates, and matching error categories can conceal different reasoning errors.
\end{enumerate}

\FloatBarrier
\section{Related Work}
\label{sec:related_work}

\paragraph*{Scientific Reasoning Evaluation.}
Scientific reasoning benchmarks range from general evaluations \citep{hendrycks2021mmlu, wang2024mmlupro, lu2022scienceqa, rein2024gpqa} to specialized mathematical and physics tasks \citep{hendrycks2021math, he2024olympiadbench, xu2025ugphysics, qiu2025phybench}. Beyond measuring problem-solving performance, diagnosing reasoning weaknesses requires understanding how models reason and how consistently they perform across evaluations. Step-level verification \citep{lightman2023letsverify} and PRISM-Physics \citep{zhao2026prismphysics} examine intermediate reasoning, while multi-sample evaluation characterizes performance across repeated attempts \citep{wang2023selfconsistency, chen2021codex}. SymPyBench \citep{imani2026sympybench} further enables evaluation across parameterized physics problems with executable solutions. Connecting these perspectives, \textsc{Pace} investigates whether specific reasoning errors recur across repeated evaluations and scientifically validated problem variations.

\paragraph*{Dynamic and Failure-Driven Evaluation.}
Dynamic evaluation addresses limitations of fixed benchmarks through adversarial collection and automated test generation \citep{nie2020adversarial, kiela2021dynabench, zhu2024dyval, zhang2024darg, mirzadeh2025gsmsymbolic}. More directly, StressEval \citep{chen2026stresseval} uses Difficulty Cards to guide synthesis based on failure bottlenecks and triggering conditions. Self-evolving evaluation \citep{wang2025benchmarkselfevolving} and task elicitation \citep{brown2025taskelicitation} seek systematic model weaknesses, while ProbeLLM \citep{huang2026probellm} explores verifiable failure regions and summarizes failure modes. \textsc{Pace} extends failure-driven evaluation from eliciting failures to diagnosing specific reasoning weaknesses, examining whether probes induce failures, whether these failures persist, and whether the original reasoning error recurs. Table~\ref{tab:related_comparison} compares representative frameworks.

\begin{table}[!htbp]
\centering

\small
\setlength{\tabcolsep}{3pt}
\renewcommand{\arraystretch}{1.18}

\resizebox{0.97\textwidth}{!}{%
\begin{tabular}{@{}lccccccc@{}}
\toprule
Feature
& Step Verifier
& UGPhysics
& PRISM-Physics
& SymPyBench
& StressEval
& ProbeLLM
& \textbf{\textsc{Pace} (Ours)} \\
\midrule

Dynamic Generation
& \no & \no & \no & \yes & \yes & \yes & \yes \\

Quality Validation
& \no & \yes & \yes & \yes & \yes & \yes & \yes \\

Process Analysis
& \yes & \no & \yes & \no & \yes & \no & \yes \\

Failure Diagnosis
& \no & \yes & \yes & \yes & \yes & \yes & \yes \\

Repeated Evaluation
& \no & \no & \no & \no & \no & \no & \yes \\

Mechanism Attribution
& \no & \no & \no & \no & \no & \partialyes & \yes \\

\bottomrule
\end{tabular}%
}
\caption{
Design-level comparison of reasoning-evaluation frameworks.
\textcolor{pacegreen}{\checkmark}: explicit coverage;
--: no explicit coverage;
Partial: related coverage.
The last two rows concern failure stability and original error recurrence, respectively.
}
\label{tab:related_comparison}
\end{table}

\FloatBarrier
\section{Method}
\label{sec:method}

\begin{figure}[!htbp]
\centering
\includegraphics[width=\textwidth,trim=20pt 15pt 25pt 15pt,clip]{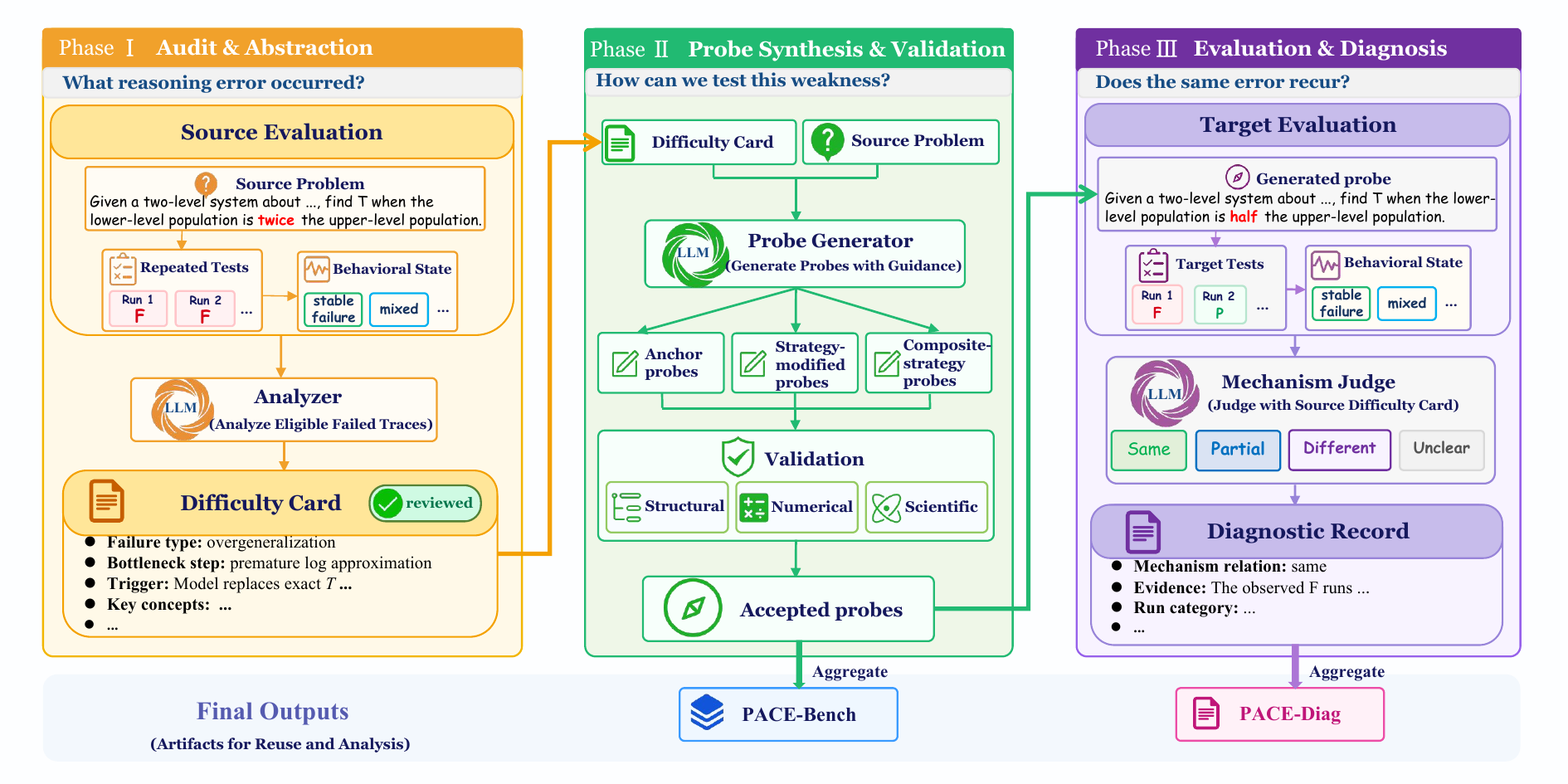}
\caption{
Overview of \textsc{Pace}.
Phase I examines observed failures and identifies reasoning errors.
Phase II constructs and validates probes targeting these errors.
Phase III examines whether models fail these probes and whether the original errors recur.
Validated probes form \textsc{Pace}-Bench; diagnostic records form \textsc{Pace}-Diag.
}
\label{fig:pace_architecture}
\end{figure}

To diagnose recurring reasoning weaknesses, we need to establish what reasoning error occurred, construct related problems that test the same weakness, and examine whether the error recurs. Figure~\ref{fig:pace_architecture} illustrates how \textsc{Pace} addresses these three questions.

\subsection{Phase I: Audit and Abstraction}
\label{sec:auditing}

We first reevaluate initially failed source problems to examine whether their failures persist. Let $v$ denote a source problem $x$ or a generated probe $q$, and let $z_t(v)\in\{\mathrm{P},\mathrm{F},\mathrm{U}\}$ denote its pass, fail, or unresolved outcome at evaluation $t$. Repeated outcomes are classified as stable pass (all $\mathrm{P}$), stable failure (all $\mathrm{F}$), mixed (both $\mathrm{P}$ and $\mathrm{F}$ without $\mathrm{U}$), or unresolved (any $\mathrm{U}$). Unresolved outcomes are not counted as failures (Appendix~\ref{app:adjudication}). Any source problem with an observed failure remains eligible for further diagnosis: \textbf{persistence is measured rather than required.}

A benchmark-scored failure does not necessarily indicate a reasoning error. We therefore examine the model's reasoning, problem statement, and reference answer together, excluding reference or scoring errors, equivalent answers, ambiguities, and cases with insufficient evidence.

To study the same reasoning weakness across different problems, we adapt the Difficulty Cards introduced by StressEval \citep{chen2026stresseval}. We characterize a failure mechanism by the specific reasoning step, physical assumption, or knowledge application responsible for an incorrect conclusion. The analyzer produces both a failure summary describing the original failure and Difficulty Cards abstracting specific reasoning errors. Each Card records the error, its physical assumptions and triggering conditions, and evidence distinguishing incorrect from valid reasoning. Cards are checked by a separate reviewer model. Each accepted Card, together with its source record (problem, reference, and failure evidence), forms a diagnostic seed. The reviewed Card provides a common reference for probe generation and mechanism attribution (Appendices~\ref{app:card} and~\ref{app:judge}).

\subsection{Phase II: Probe Synthesis and Validation}
\label{sec:cards}

To examine whether reasoning errors recur when the problem form changes, \textsc{Pace} generates probes using diagnostic seeds and accompanying failure summaries. We vary the problem form through three routes: \emph{anchor} probes introduce minimal parameter or surface changes; \emph{strategy-modified} probes apply one predefined transformation strategy; and \emph{composite-strategy} probes apply one or two strategies through bounded structural or compositional changes. By targeting the same reasoning weakness through different transformations, these routes allow us to compare its recurrence across problem forms (Appendix~\ref{app:synthesis}). Appendix~\ref{app:diagnostic-ablation} examines the contributions of Difficulty Cards and failure summaries to probe validity.

To ensure \textbf{scientific validity and diagnostic relevance}, each candidate undergoes three validation stages. \emph{Structural checks} assess problem completeness, answer format, and leakage; \emph{numerical checks} use executable code to verify calculations, units, and answer consistency; and \emph{scientific review} examines physical consistency and whether the probe still targets the intended reasoning weakness. Failed executable checks cannot be overridden by LLM-based review (Appendix~\ref{app:validation}). Validated probes form \textsc{Pace}-Bench. Whether these probes induce failures and whether the original errors recur are examined separately in Phase III.

\subsection{Phase III: Evaluation and Diagnosis}
\label{sec:attribution}

Each validated probe is evaluated $K$ times on a target model. We examine two questions separately: \textbf{whether the model fails the probe and whether the original reasoning error recurs}. Each probe--target model pair constitutes one observation. Any pair with at least one failure is eligible for mechanism attribution, regardless of its behavioral stability.

To determine whether the original reasoning error recurs, a judge model compares all failed responses from the target model on each probe with the source Difficulty Card and assigns a mechanism relation $m(q)\in\{\mathrm{Same},\mathrm{Partial},\mathrm{Different},\mathrm{Unclear}\}$. \emph{Same} indicates recurrence of the original reasoning error across all observed failed runs; \emph{Partial} indicates partial recurrence of the original reasoning error or inconsistent recurrence across failed runs; \emph{Different} identifies a different reasoning error; and \emph{Unclear} denotes insufficient evidence (Appendices~\ref{app:schema} and~\ref{app:judge}).

We measure how often probes induce failures (\emph{failure occurrence}) and how often the original reasoning error recurs among failed probes (\emph{mechanism recurrence}). Let $\mathcal{Q}$ denote validated probes with evaluation records for that target model. Define $\mathcal{Q}_R=\{q\in\mathcal{Q}:\exists t,\ z_t(q)\in\{\mathrm{P},\mathrm{F}\}\}$ as probes with at least one resolved outcome, and $\mathcal{Q}_F=\{q\in\mathcal{Q}_R:\exists t,\ z_t(q)=\mathrm{F}\}$ as probes inducing at least one failure. \emph{Failure occurrence} is $|\mathcal{Q}_F|/|\mathcal{Q}_R|$. Conditional on probe failure, mechanism recurrence is measured under two thresholds. For $r\in\{\mathrm{Same},\mathrm{Partial}\}$, let $N_r=|\{q\in\mathcal{Q}_F:m(q)=r\}|$. Then
\begin{align}
R_{\text{strict}} &= \frac{N_{\mathrm{Same}}}{|\mathcal{Q}_F|} \\[6pt]
R_{\text{broad}} &= \frac{N_{\mathrm{Same}}+N_{\mathrm{Partial}}}{|\mathcal{Q}_F|}
\end{align}

The gap between the two rates captures partial recurrence. We also classify individual failed responses using a predefined error taxonomy (Appendix~\ref{app:categories}), whereas mechanism attribution assigns one relation to each probe--target pair based on all its failed responses. Both results are recorded in \textsc{Pace}-Diag.

\FloatBarrier
\section{Experiments}
\label{sec:experiments}

To understand reasoning weaknesses, we first need to determine whether observed failures reflect genuine reasoning errors, then understand the relationship between repeated failure and recurrence of specific errors, and finally identify which weaknesses are shared or specific to individual models and domains. Following this plan, we conduct a series of diagnostic experiments, complemented by multiple levels of validation.

\subsection{Experimental Setup}
\label{sec:setup}

\textbf{Datasets \& Models.} We use 1,865 source problems from UGPhysics~\citep{xu2025ugphysics}, covering electromagnetism, statistical mechanics, and atomic physics. We investigate reasoning weaknesses from two perspectives: variation across physics domains and recurrence across models.

In the \textbf{cross-domain setting}, we evaluate Gemini 3.7 Flash~\citep{google2026gemini37flash} across all three physics subfields to examine domain-dependent reasoning failures. In the \textbf{cross-model setting}, we fix atomic physics and use GPT-5.6 Sol~\citep{openai2026gpt56}, Gemini 3.7 Flash, and Kimi K3~\citep{moonshot2026kimik3} as both source and target models. Failures from each source model are audited to construct validated probes for all three target models, forming a $3\times3$ matrix including evaluation on the source model itself.

The diagnostic pipeline uses MiniMax-M3 \citep{minimax2026m3} for source-failure analysis and probe generation, and DeepSeek V4 Flash \citep{deepseek2026v4} for validation and mechanism attribution. This separates probe generation and validation across different models (Appendix~\ref{app:constants}).

\textbf{Evaluation Protocol.} Initial failures are identified using adapted and extended benchmark grading scripts, supplemented by LLM-based final-answer verification. We repeat each evaluation three times ($K=3$) to distinguish stable from mixed outcomes while controlling evaluation costs, allowing up to two recovery attempts for unresolved outcomes. To compare the stability of correct and incorrect outcomes, the cross-domain experiment also reevaluates a 20\% sample of initially correct cases. The cross-model experiment reuses existing failure seeds without an additional control sample.

\subsection{Which Benchmark Failures Reveal Reasoning Errors?}
\label{sec:diagnostic_seeds}

Failure-driven evaluation typically starts from benchmark-scored failures. But how persistent are these failures, and do they provide reliable evidence of reasoning errors?

\begin{figure}[!htbp]
    \centering
    \includegraphics[width=0.7\columnwidth]{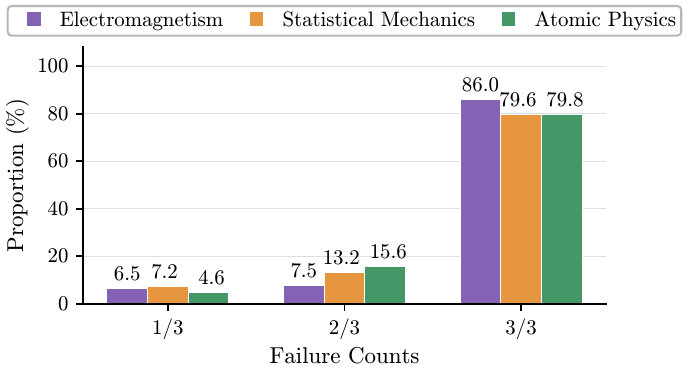}
    \caption{Failure persistence across three evaluations with complete P/F trajectories, grouped by subfield ($n=93$, 152, and 218, respectively).}
    \label{fig:persistence}
\end{figure}

\textbf{Most initially failed problems remain failed across repeated evaluations.} As shown in Figure~\ref{fig:persistence}, among initially failed problems with three resolved outcomes, approximately 81\% fail in all three evaluations. Meanwhile, 91.8\% of the initially correct control cases ($n=268$) remain correct across repeated evaluations. However, repeated disagreement with a reference answer does not necessarily indicate a reasoning error.

\begin{figure}[!htbp]
\centering
\begin{subfigure}[t]{.48\textwidth}
\centering
\includegraphics[width=\linewidth]{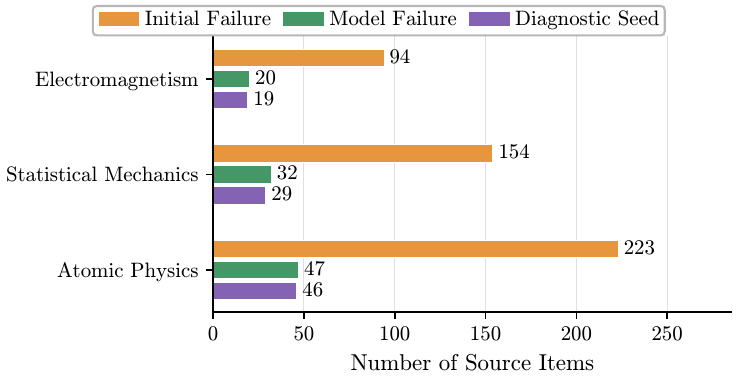}
\caption{Source qualification}
\label{fig:qualification}
\end{subfigure}\hfill
\begin{subfigure}[t]{.48\textwidth}
\centering
\includegraphics[width=\linewidth]{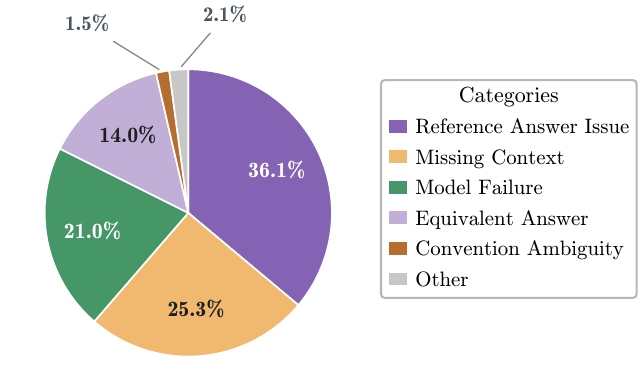}
\caption{Source-audit outcomes}
\label{fig:audit_reasons}
\end{subfigure}
\caption{Source-side audit of initial failures: selection of diagnostic seeds and distribution of audit outcomes.}
\end{figure}

\textbf{Many benchmark-scored failures do not provide reliable evidence of model reasoning errors.} Of 471 initial failures in the cross-domain evaluation, only 99 are identified as model failures, yielding 94 diagnostic seeds with accepted Difficulty Cards, as shown in Figure~\ref{fig:qualification}. Figure~\ref{fig:audit_reasons} further shows that reference and scoring issues, equivalent answers, and missing scientific context account for much of the difference. For example, an apparent failure in an electrostatics problem arises from algebraically equivalent expressions for the potential rather than an incorrect final answer (Appendix~\ref{app:source_audit}). 

These findings highlight the importance of auditing failures before further evaluation or data synthesis: probes generated directly from scored failures may inherit benchmark defects rather than target model reasoning weaknesses.

\FloatBarrier
\subsection{When Do Probe Failures Reveal the Same Reasoning Error?}
\label{sec:recurrence}

Having identified specific reasoning errors in source problems, we now examine whether these errors recur on validated probes.

\textbf{Models may fail targeted probes without making the original reasoning error.} Among 649 probe--target observations with at least one failure in the atomic-physics evaluation, strict recurrence ($R_{\text{strict}}$) is 56.4\%, while broad recurrence ($R_{\text{broad}}$) reaches 71.6\%. The gap reveals cases where the original error recurs only partially or in some failed attempts.

\textbf{Targeted reasoning errors recur differently across models, even when the models fail at similar rates.} As shown in Table~\ref{tab:transfer}, on GPT-derived probes, GPT and Kimi exhibit nearly identical failure occurrence (63.8\% vs.\ 63.9\%), but markedly different strict recurrence (67.6\% vs.\ 48.7\%). On Kimi-derived probes, Gemini exhibits lower failure occurrence than Kimi (39.7\% vs.\ 62.3\%), yet higher strict recurrence (64.6\% vs.\ 52.6\%). Even among 59 GPT-derived probes failed by both GPT and Kimi, 42.4\% exhibit different recurrence labels
(Appendix~\ref{app:paired_failures}). Models also differ in the extent of recurrence: Kimi exhibits a higher proportion of \textit{Partial} recurrence (20.9\% vs. 11.4\%--12.8\% for GPT and Gemini) among failed probe--target observations. The broad recurrence matrix is provided in Appendix~\ref{app:broad_recurrence}.

\begin{table}[!htbp]
\centering

\small
\setlength{\tabcolsep}{5pt}

\begin{minipage}[t]{0.47\textwidth}
\centering
\textit{(a) Failure occurrence} \\[3pt]
\begin{tabular}{lccc}
\toprule
 & \multicolumn{3}{c}{Target model} \\
\cmidrule(lr){2-4}
Source model & GPT & Gemini & Kimi \\
\midrule
GPT    & 63.8 & 49.2 & 63.9 \\
Gemini & 65.3 & 74.2 & 63.8 \\
Kimi   & 48.3 & 39.7 & 62.3 \\
\bottomrule
\end{tabular}
\end{minipage}
\hfill
\begin{minipage}[t]{0.47\textwidth}
\centering
\textit{(b) Strict recurrence} \\[3pt]
\begin{tabular}{lccc}
\toprule
 & \multicolumn{3}{c}{Target model} \\
\cmidrule(lr){2-4}
Source model & GPT & Gemini & Kimi \\
\midrule
GPT    & 67.6 & 58.3 & 48.7 \\
Gemini & 48.1 & 68.4 & 44.4 \\
Kimi   & 57.1 & 64.6 & 52.6 \\
\bottomrule
\end{tabular}
\end{minipage}
\caption{
Cross-model failure occurrence and strict mechanism recurrence.
Within each source-model pool, all targets receive the same frozen probe set.
All values are percentages.
}
\label{tab:transfer}
\end{table}

\begin{table}[!htbp]
\centering
\small
\renewcommand{\arraystretch}{1.15}
\setlength{\tabcolsep}{4pt}
\begin{tabular*}{0.75\linewidth}{@{\extracolsep{\fill}}lrrr@{}}
\toprule
\textbf{Failed target runs} & \textbf{$n$} & \textbf{Strict (\%)} & \textbf{Broad (\%)} \\
\midrule
1/3 & 100 & 56.0 & 68.0 \\
2/3 & 83 & 50.6 & 67.5 \\
3/3 & 409 & 58.9 & 74.8 \\
\bottomrule
\end{tabular*}
\caption{Mechanism recurrence by failure count in the atomic cross-model evaluation, including only failed probe--target observations with complete P/F trajectories.}
\label{tab:persistence_recurrence}
\end{table}

\begingroup\clubpenalty=10000
Beyond failure occurrence, we examine whether behavioral persistence provides stronger evidence of mechanism recurrence. \textbf{Stable failures exhibit higher broad recurrence, but full recurrence shows no consistent increase with failure count.} As shown in Table~\ref{tab:persistence_recurrence}, even among observations with three failed evaluations, 41.1\% do not show full recurrence of the original error.
Additional failed responses can reveal other reasoning errors rather than provide further evidence of the original error's recurrence.
Similarly, 23.9\% of stable failures on Gemini's own
probes across physics domains lack strict recurrence
(Appendix~\ref{app:target_stability}).\par\endgroup

While repeated evaluations examine failures on a fixed problem, \textbf{controlled problem variations reveal how reasoning weaknesses persist across different problem forms.} To compare probes targeting the same reasoning errors, we retain 136 Cards with validated probes from all three routes (408 probes) and average results equally across five settings where the source and target models are the same (Appendix~\ref{app:matched_routes}). Anchor and strategy-modified probes exhibit similar strict
recurrence (74.2\% vs. 72.3\%) despite markedly different
failure occurrence (76.7\% vs. 59.2\%). Meanwhile,
strategy-modified and composite-strategy probes have
nearly identical TF-IDF similarity to their sources (0.599 vs. 0.598),
yet differ in strict recurrence (72.3\% vs. 61.1\%). These results show that more diverse problems can still target the same reasoning errors, as strategy-modified probes achieve nearly the same strict recurrence rate as anchor probes among failed cases. How a problem is modified matters for error recurrence, even when textual similarity is nearly identical.

\FloatBarrier
\subsection{What Do Error Categories Reveal About Reasoning Weaknesses?}
\label{sec:error_categories}

Having examined whether specific reasoning errors recur, we now ask which errors dominate and what their categories reveal about recurrence. Using the predefined taxonomy (Appendix~\ref{app:categories}), we examine error distributions, recurrence patterns across categories, and agreement between categories and specific reasoning errors.

\begin{figure}[!htbp]
\centering
\begin{subfigure}[t]{.48\textwidth}
\centering
\includegraphics[width=\linewidth]{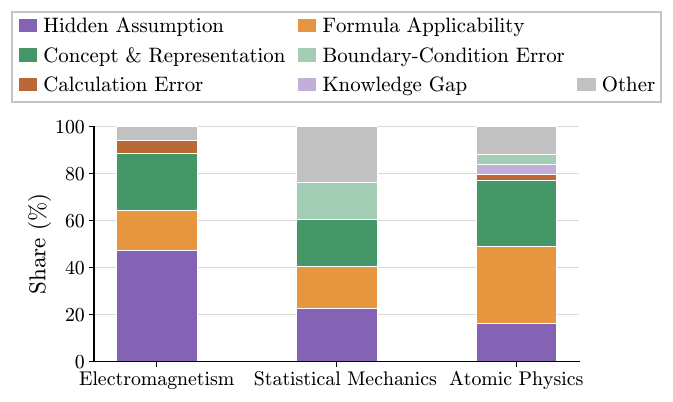}
\caption{Cross-domain}
\label{fig:cross_domain}
\end{subfigure}\hfill
\begin{subfigure}[t]{.48\textwidth}
\centering
\includegraphics[width=\linewidth]{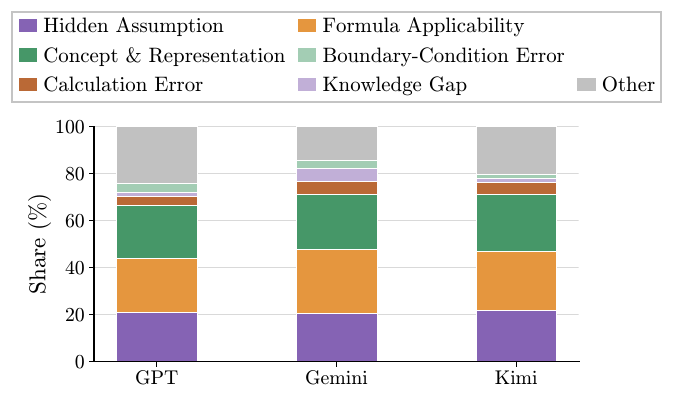}
\caption{Cross-model}
\label{fig:cross_model}
\end{subfigure}
\caption{Failure categories among failed target runs: (a) Gemini across physics domains; (b) GPT, Gemini, and Kimi on shared atomic probe pools. See Appendix~\ref{app:categories} for the taxonomy.}
\end{figure}

\textbf{Physical modeling and knowledge application emerge as shared reasoning bottlenecks, alongside model- and domain-specific error patterns.} As shown in Figure~\ref{fig:cross_domain}, hidden-assumption failures dominate electromagnetism, formula-applicability failures are prominent in atomic physics, and boundary-condition or approximation failures are more frequent in statistical mechanics. In the atomic cross-model evaluation, formula applicability, concept/representation, and hidden assumptions jointly account for 66.6\%--71.2\% of failed runs across the three models, whereas calculation/algebra accounts for only 3.6\%--5.6\% (Figure~\ref{fig:cross_model}). Gemini exhibits a higher share of formula-applicability errors (27.5\%), while GPT has a larger \emph{Other} category (24.1\%). These findings suggest prioritizing physical problem formulation, formula selection, and assumption checking in evaluation and training data, while adapting these priorities to individual models and domains.

\begin{figure}[!htbp]
    \centering
    \begin{subfigure}[t]{.32\textwidth}
        \centering
        \includegraphics[width=\linewidth]{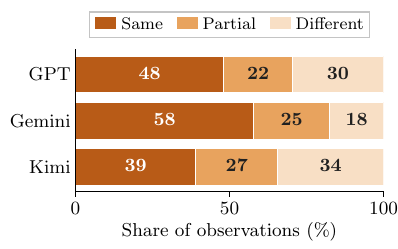}
        \caption{Formula applicability}
    \end{subfigure}\hfill
    \begin{subfigure}[t]{.32\textwidth}
        \centering
        \includegraphics[width=\linewidth]{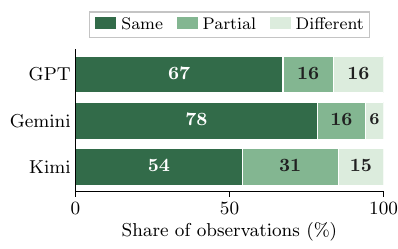}
        \caption{Concept \& representation}
    \end{subfigure}\hfill
    \begin{subfigure}[t]{.32\textwidth}
        \centering
        \includegraphics[width=\linewidth]{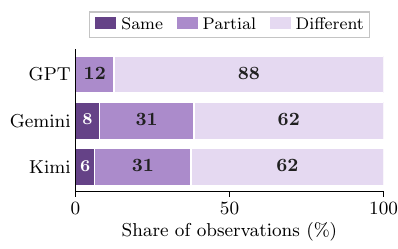}
        \caption{Calculation error}
    \end{subfigure}
    \caption{Mechanism recurrence across target failure categories. Each probe--target observation is counted once per category present in its failed runs.}
    \label{fig:mechanism_profiles}
\end{figure}

Frequency is only one aspect of these errors. As shown in Figure~\ref{fig:mechanism_profiles}, \textbf{concept and representation errors more often accompany full recurrence of the original error, whereas calculation errors predominantly accompany different reasoning errors}. Formula-applicability errors span complete recurrence, partial recurrence, and different mechanisms.

These patterns raise the question of whether matching categories identify the same breakdown. \textbf{Matching error categories is neither sufficient nor necessary for full recurrence of the original reasoning error.} After normalizing source and target labels to a shared taxonomy, 107 of the 451 probe--target observations (23.7\%) with all failed runs aligned with the source category are not attributed as \textit{Same}. Conversely, 22 \textit{Same} observations have no category-aligned failed run (Appendix~\ref{app:category_crosstab}). A model may correctly handle the original reasoning challenge but fail at another step within the same error category. Such cases reveal differences in specific reasoning abilities even when both the outcome and error category remain unchanged. Error categories help identify broad areas of weakness, while mechanism-level diagnosis supports the selection of samples targeting specific reasoning errors for evaluation and model improvement.

\subsection{Diagnostic Reliability and Robustness}
\label{sec:human_audit}

We now assess the reliability and robustness of these
diagnostic findings through human audits and
attribution sensitivity analyses.

\textbf{Pipeline audit.} Four physics-background reviewers
independently assess 50 cases per stage (300 cases total),
distinguishing fully supported judgments, minor caveats,
and invalidating issues. At least 93\% of ratings support
the judgments at each stage, with lower full-support rates
in downstream diagnosis and end-to-end evaluation.
Disagreements mainly involve implicit physical assumptions,
co-occurring errors, and partial mechanism recurrence.
Detailed ratings are reported in
Appendix~\ref{app:human-sampling}
(Table~\ref{tab:human_audit}).

\textbf{Independent blinded audit.} Complementing the pipeline audit, three physics-background experts independently assess a stratified sample of 76 failed probe--target observations (approximately 10\% of eligible cases) using the original scientific evidence, without access to \textsc{Pace}'s Cards, attribution labels, or rationales.
Experts show high agreement (Fleiss' $\kappa=0.850$),
and their majority judgments agree with \textsc{Pace}
in 81.6\% of cases.
Independent judgments also reveal the limits of
category-based diagnosis: experts judge 8 of 46 fully
category-aligned atomic-physics observations as
non-\textit{Same}.
Most disagreements between valid labels occur when experts identify full recurrence but the automated judge identifies partial recurrence or a different mechanism. Some of these disagreements may arise from differences in the granularity of error characterization
(Appendix~\ref{app:blinded_audit}).

\textbf{Attribution sensitivity.} We vary the judge model or Card format while keeping the probes, target responses, and attribution rubric fixed. Across the same 649 probe--target observations, strict recurrence ranges from 56.4\% to 60.9\%, broad recurrence from 71.6\% to 75.2\%, and exact label agreement with the original configuration from 83.2\% to 90.0\% (Appendix~\ref{app:sensitivity}).

Together, these analyses provide complementary evidence of diagnostic reliability: the pipeline audit supports the validity of individual diagnostic stages, the blinded audit independently corroborates mechanism-level judgments, and the sensitivity analysis shows that the aggregate recurrence findings remain stable across judge models and Card representations. Further analyses assess component-specific functions
(Appendix~\ref{app:quality_control}).

\subsection{External Validation}
\label{sec:external}

To assess applicability beyond UGPhysics, we evaluate \textsc{Pace} on the official text-only subset of PHYSICS~\citep{feng2025physics}, an independent multimodal benchmark covering six physics domains. As shown in Table~\ref{tab:external_validation}, 65 of 66 candidate probes pass validation, supporting the applicability of the probe-construction protocol beyond the original benchmark. \textbf{The distinction between probe failure and mechanism recurrence persists in this external setting.} Strict recurrence reaches 70.8\%, while nearly three in ten failed probes lack full recurrence of the original error (Appendix~\ref{app:external}).

\begin{table}[!htbp]
\centering
\small
\renewcommand{\arraystretch}{1.15}
\setlength{\tabcolsep}{4pt}
\begin{tabular*}{0.65\linewidth}{@{\extracolsep{\fill}}lr@{}}
\toprule
\textbf{Stage / metric} & \textbf{Value} \\
\midrule
Retained text-only problems & 999 \\
Admitted diagnostic seeds & 24 \\
Candidate probes & 66 \\
Passed validation & 65 \\
\midrule
Failure occurrence & 73.8\% \\
Strict mechanism recurrence & 70.8\% \\
Broad mechanism recurrence & 79.2\% \\
\bottomrule
\end{tabular*}
\caption{External validation on PHYSICS with Gemini 3.7 Flash.}
\label{tab:external_validation}
\end{table}

\section{Discussion}
\label{sec:discussion}

Our findings reveal distinct error recurrence patterns across models, error types, and problem variations. Failure occurrence, behavioral persistence, and error recurrence provide complementary information about reasoning weaknesses. Reasoning evaluation should therefore examine not only how consistently models fail, but also which specific reasoning errors recur and under what conditions.

These findings inform targeted evaluation and training data construction. Shared reasoning bottlenecks suggest emphasizing formula applicability, physical assumptions, and conceptual representations. Diverse problem forms can probe specific reasoning errors, while model-specific recurrence patterns motivate tailored sample selection and annotation. Source auditing supports benchmark refinement. We provide a diagnostic SKILL package and PACE-Bench to facilitate adoption.

\section*{Limitations}

Our empirical evaluation focuses on text-based physics reasoning, and the applicability of \textsc{Pace} to other scientific domains remains to be explored. 
Scientific judgments can depend on domain-specific conventions, standard approximations, and physical assumptions, sometimes leading to differences in interpretation even among experts. Our human audits and boundary-case analyses help characterize such differences.
Finally, \textsc{Pace} characterizes reasoning mechanisms through observable reasoning traces rather than internal model computations, providing a basis for future studies connecting these two levels of analysis.

\FloatBarrier
\bibliographystyle{preprint}
\bibliography{custom}

@inproceedings{hendrycks2021mmlu,
title={Measuring Massive Multitask Language Understanding},
author={Dan Hendrycks and Collin Burns and Steven Basart and Andy Zou and Mantas Mazeika and Dawn Song and Jacob Steinhardt},
booktitle={International Conference on Learning Representations},
year={2021},
url={https://openreview.net/forum?id=d7KBjmI3GmQ}
}

@inproceedings{
zhao2026prismphysics,
title={{PRISM}-Physics: Causal {DAG}-Based Process Evaluation for Physics Reasoning},
author={Wanjia Zhao and Qinwei Ma and Jingzhe Shi and Shirley Wu and Jiaqi Han and Yijia Xiao and Si-Yuan Chen and Xiao Luo and Ludwig Schmidt and James Zou},
booktitle={The Fourteenth International Conference on Learning Representations},
year={2026},
url={https://openreview.net/forum?id=4PZMeopXzP}
}

@inproceedings{
wang2024mmlupro,
title={{MMLU-Pro}: A More Robust and Challenging Multi-Task Language Understanding Benchmark},
author={Yubo Wang and Xueguang Ma and Ge Zhang and Yuansheng Ni and Abhranil Chandra and Shiguang Guo and Weiming Ren and Aaran Arulraj and Xuan He and others},
booktitle={The Thirty-eighth Conference on Neural Information Processing Systems Datasets and Benchmarks Track},
year={2024},
url={https://openreview.net/forum?id=y10DM6R2r3}
}

@inproceedings{
rein2024gpqa,
title={{GPQA}: A Graduate-Level Google-Proof Q\&A Benchmark},
author={David Rein and Betty Li Hou and Asa Cooper Stickland and Jackson Petty and Richard Yuanzhe Pang and Julien Dirani and Julian Michael and Samuel R. Bowman},
booktitle={First Conference on Language Modeling},
year={2024},
url={https://openreview.net/forum?id=Ti67584b98}
}

@inproceedings{lu2022scienceqa,
title={Learn to Explain: Multimodal Reasoning via Thought Chains for Science Question Answering},
author={Pan Lu and Swaroop Mishra and Tony Xia and Liang Qiu and Kai-Wei Chang and Song-Chun Zhu and Oyvind Tafjord and Peter Clark and Ashwin Kalyan},
booktitle={Advances in Neural Information Processing Systems},
editor={Alice H. Oh and Alekh Agarwal and Danielle Belgrave and Kyunghyun Cho},
year={2022},
url={https://openreview.net/forum?id=HjwK-Tc_Bc}
}

@inproceedings{
hendrycks2021math,
title={Measuring Mathematical Problem Solving With the {MATH} Dataset},
author={Dan Hendrycks and Collin Burns and Saurav Kadavath and Akul Arora and Steven Basart and Eric Tang and Dawn Song and Jacob Steinhardt},
booktitle={Thirty-fifth Conference on Neural Information Processing Systems Datasets and Benchmarks Track (Round 2)},
year={2021},
url={https://openreview.net/forum?id=7Bywt2mQsCe}
}

@inproceedings{he2024olympiadbench,
    title = "{O}lympiad{B}ench: A Challenging Benchmark for Promoting {AGI} with Olympiad-Level Bilingual Multimodal Scientific Problems",
    author = "He, Chaoqun  and
      Luo, Renjie  and
      Bai, Yuzhuo  and
      Hu, Shengding  and
      Thai, Zhen  and
      Shen, Junhao  and
      Hu, Jinyi  and
      Han, Xu  and
      Huang, Yujie  and
      Zhang, Yuxiang  and
      Liu, Jie  and
      Qi, Lei  and
      Liu, Zhiyuan  and
      Sun, Maosong",
    editor = "Ku, Lun-Wei  and
      Martins, Andre  and
      Srikumar, Vivek",
    booktitle = "Proceedings of the 62nd Annual Meeting of the Association for Computational Linguistics (Volume 1: Long Papers)",
    month = aug,
    year = "2024",
    address = "Bangkok, Thailand",
    publisher = "Association for Computational Linguistics",
    url = "https://aclanthology.org/2024.acl-long.211/",
    doi = "10.18653/v1/2024.acl-long.211",
    pages = "3828--3850"
}

@inproceedings{
xu2025ugphysics,
title={{UGP}hysics: A Comprehensive Benchmark for Undergraduate Physics Reasoning with Large Language Models},
author={Xin Xu and Qiyun Xu and Tong Xiao and Tianhao Chen and Yuchen Yan and Jiaxin ZHANG and Shizhe Diao and Can Yang and Yang Wang},
booktitle={Forty-second International Conference on Machine Learning},
year={2025},
url={https://openreview.net/forum?id=EmLiyZGvrR}
}

@inproceedings{
qiu2025phybench,
title={{PHYB}ench: Holistic Evaluation of Physical Perception and Reasoning in Large Language Models},
author={Shi Qiu and Shaoyang Guo and Zhuo-Yang Song and Yunbo Sun and Zeyu Cai and Jiashen Wei and others},
booktitle={The Thirty-ninth Annual Conference on Neural Information Processing Systems Datasets and Benchmarks Track},
year={2025},
url={https://openreview.net/forum?id=brG8FPq1cf}
}

@inproceedings{nie2020adversarial,
    title = "Adversarial {NLI}: A New Benchmark for Natural Language Understanding",
    author = "Nie, Yixin  and
      Williams, Adina  and
      Dinan, Emily  and
      Bansal, Mohit  and
      Weston, Jason  and
      Kiela, Douwe",
    editor = "Jurafsky, Dan  and
      Chai, Joyce  and
      Schluter, Natalie  and
      Tetreault, Joel",
    booktitle = "Proceedings of the 58th Annual Meeting of the Association for Computational Linguistics",
    month = jul,
    year = "2020",
    address = "Online",
    publisher = "Association for Computational Linguistics",
    url = "https://aclanthology.org/2020.acl-main.441/",
    doi = "10.18653/v1/2020.acl-main.441",
    pages = "4885--4901"
}

@inproceedings{kiela2021dynabench,
    title = "Dynabench: Rethinking Benchmarking in {NLP}",
    author = "Kiela, Douwe  and
      Bartolo, Max  and
      Nie, Yixin  and
      Kaushik, Divyansh  and
      Geiger, Atticus  and
      Wu, Zhengxuan  and
      Vidgen, Bertie  and
      Prasad, Grusha  and
      Singh, Amanpreet  and
      Ringshia, Pratik  and
      Ma, Zhiyi  and
      Thrush, Tristan  and
      Riedel, Sebastian  and
      Waseem, Zeerak  and
      Stenetorp, Pontus  and
      Jia, Robin  and
      Bansal, Mohit  and
      Potts, Christopher  and
      Williams, Adina",
    editor = "Toutanova, Kristina  and
      Rumshisky, Anna  and
      Zettlemoyer, Luke  and
      Hakkani-Tur, Dilek  and
      Beltagy, Iz  and
      Bethard, Steven  and
      Cotterell, Ryan  and
      Chakraborty, Tanmoy  and
      Zhou, Yichao",
    booktitle = "Proceedings of the 2021 Conference of the North American Chapter of the Association for Computational Linguistics: Human Language Technologies",
    month = jun,
    year = "2021",
    address = "Online",
    publisher = "Association for Computational Linguistics",
    url = "https://aclanthology.org/2021.naacl-main.324/",
    doi = "10.18653/v1/2021.naacl-main.324",
    pages = "4110--4124"
}

@inproceedings{
zhu2024dyval,
title={{DyVal}: Dynamic Evaluation of Large Language Models for Reasoning Tasks},
author={Kaijie Zhu and Jiaao Chen and Jindong Wang and Neil Zhenqiang Gong and Diyi Yang and Xing Xie},
booktitle={The Twelfth International Conference on Learning Representations},
year={2024},
url={https://openreview.net/forum?id=gjfOL9z5Xr}
}

@inproceedings{
zhang2024darg,
title={{DARG}: Dynamic Evaluation of Large Language Models via Adaptive Reasoning Graph},
author={Zhehao Zhang and Jiaao Chen and Diyi Yang},
booktitle={The Thirty-eighth Annual Conference on Neural Information Processing Systems},
year={2024},
url={https://openreview.net/forum?id=5IFeCNA7zR}
}

@inproceedings{mirzadeh2025gsmsymbolic,
title={{GSM}-Symbolic: Understanding the Limitations of Mathematical Reasoning in Large Language Models},
author={Seyed Iman Mirzadeh and Keivan Alizadeh and Hooman Shahrokhi and Oncel Tuzel and Samy Bengio and Mehrdad Farajtabar},
booktitle={The Thirteenth International Conference on Learning Representations},
year={2025},
url={https://openreview.net/forum?id=AjXkRZIvjB}
}

@inproceedings{chen2026stresseval,
      title={{StressEval}: Failure-Driven Dynamic Benchmarking for Knowledge-Intensive Reasoning in Large Language Models}, 
      author={Yongrui Chen and Yangyang Ma and Xiaoying Huang and Shenyu Zhang and Huajun Chen and Haofen Wang and Guilin Qi},
      year={2026},
      booktitle={Proceedings of the Thirty-Fifth International Joint Conference on Artificial Intelligence},
      pages={3792--3800},
      doi={10.24963/ijcai.2026/422},
      url={https://ijcai.org/proceedings/2026/422}, 
}

@inproceedings{wang2025benchmarkselfevolving,
    title = "Benchmark Self-Evolving: A Multi-Agent Framework for Dynamic {LLM} Evaluation",
    author = "Wang, Siyuan  and
      Long, Zhuohan  and
      Fan, Zhihao  and
      Huang, Xuanjing  and
      Wei, Zhongyu",
    editor = "Rambow, Owen  and
      Wanner, Leo  and
      Apidianaki, Marianna  and
      Al-Khalifa, Hend  and
      Eugenio, Barbara Di  and
      Schockaert, Steven",
    booktitle = "Proceedings of the 31st International Conference on Computational Linguistics",
    month = jan,
    year = "2025",
    address = "Abu Dhabi, UAE",
    publisher = "Association for Computational Linguistics",
    url = "https://aclanthology.org/2025.coling-main.223/",
    pages = "3310--3328"
}

@inproceedings{wang2023selfconsistency,
title={Self-Consistency Improves Chain of Thought Reasoning in Language Models},
author={Xuezhi Wang and Jason Wei and Dale Schuurmans and Quoc V Le and Ed H. Chi and Sharan Narang and Aakanksha Chowdhery and Denny Zhou},
booktitle={The Eleventh International Conference on Learning Representations },
year={2023},
url={https://openreview.net/forum?id=1PL1NIMMrw}
}

@misc{chen2021codex,
      title={Evaluating Large Language Models Trained on Code}, 
      author={Mark Chen and Jerry Tworek and Heewoo Jun and Qiming Yuan and Henrique Ponde de Oliveira Pinto and others},
      year={2021},
      eprint={2107.03374},
      archivePrefix={arXiv},
      primaryClass={cs.LG},
      url={https://arxiv.org/abs/2107.03374}, 
}

@inproceedings{lightman2023letsverify,
title={Let's Verify Step by Step},
author={Hunter Lightman and Vineet Kosaraju and Yuri Burda and Harrison Edwards and Bowen Baker and Teddy Lee and Jan Leike and John Schulman and Ilya Sutskever and Karl Cobbe},
booktitle={The Twelfth International Conference on Learning Representations},
year={2024},
url={https://openreview.net/forum?id=v8L0pN6EOi}
}

@article{
chen2024twofailures,
title={Two Failures of Self-Consistency in the Multi-Step Reasoning of {LLM}s},
author={Angelica Chen and Jason Phang and Alicia Parrish and Vishakh Padmakumar and Chen Zhao and Samuel R. Bowman and Kyunghyun Cho},
journal={Transactions on Machine Learning Research},
issn={2835-8856},
year={2024},
url={https://openreview.net/forum?id=5nBqY1y96B},
note={}
}

@misc{he2025answerinstability,
      title={Modeling and Predicting Multi-Turn Answer Instability in Large Language Models}, 
      author={Jiahang He and Rishi Ramachandran and Neel Ramachandran and Aryan Katakam and Kevin Zhu and Sunishchal Dev and Ashwinee Panda and Aryan Shrivastava},
      year={2025},
      eprint={2511.10688},
      archivePrefix={arXiv},
      primaryClass={cs.CL},
      url={https://arxiv.org/abs/2511.10688}, 
}

@inproceedings{
huang2026probellm,
title={Probe{LLM}: Automating Principled Diagnosis of {LLM} Failures},
author={Yue Huang and Zhengzhe Jiang and Yuchen Ma and Yu Jiang and Xiangqi Wang and Yujun Zhou and Yuexing Hao and Kehan Guo and Pin-Yu Chen and Marzyeh Ghassemi and Stefan Feuerriegel and Xiangliang Zhang},
booktitle={Forty-third International Conference on Machine Learning},
year={2026},
url={https://openreview.net/forum?id=2rHDObXYYH}
}

@inproceedings{brown2025taskelicitation,
    title = "Adaptively profiling models with task elicitation",
    author = "Brown, Davis  and
      Balehannina, Prithvi  and
      Jin, Helen  and
      Havaldar, Shreya  and
      Hassani, Hamed  and
      Wong, Eric",
    editor = "Christodoulopoulos, Christos  and
      Chakraborty, Tanmoy  and
      Rose, Carolyn  and
      Peng, Violet",
    booktitle = "Proceedings of the 2025 Conference on Empirical Methods in Natural Language Processing",
    month = nov,
    year = "2025",
    address = "Suzhou, China",
    publisher = "Association for Computational Linguistics",
    url = "https://aclanthology.org/2025.emnlp-main.1270/",
    doi = "10.18653/v1/2025.emnlp-main.1270",
    pages = "24985--25020",
    ISBN = "979-8-89176-332-6"
}

@inproceedings{imani2026sympybench,
    title = "{S}ym{P}y{B}ench: A Dynamic Benchmark for Scientific Reasoning with Executable Python Code",
    author = "Imani, Shima  and
      Moon, Seungwhan  and
      Ahmadyan, Adel  and
      Zhang, Lu  and
      Kirmani, Ahmed  and
      Damavandi, Babak",
    editor = {Matusevych, Yevgen  and
      Eryi{\u{g}}it, G{\"u}l{\c{s}}en  and
      Aletras, Nikolaos},
    booktitle = "Proceedings of the 19th Conference of the {E}uropean Chapter of the {A}ssociation for {C}omputational {L}inguistics (Volume 5: Industry Track)",
    month = mar,
    year = "2026",
    address = "Rabat, Morocco",
    publisher = "Association for Computational Linguistics",
    url = "https://aclanthology.org/2026.eacl-industry.8/",
    doi = "10.18653/v1/2026.eacl-industry.8",
    pages = "105--118",
    ISBN = "979-8-89176-384-5"
}

@inproceedings{feng2025physics,
    title = "Physics: Benchmarking Foundation Models on University-Level Physics Problem Solving",
    author = "Feng, Kaiyue  and
      Zhao, Yilun  and
      Liu, Yixin  and
      Yang, Tianyu  and
      Zhao, Chen  and
      Sous, John  and
      Cohan, Arman",
    editor = "Che, Wanxiang  and
      Nabende, Joyce  and
      Shutova, Ekaterina  and
      Pilehvar, Mohammad Taher",
    booktitle = "Findings of the Association for Computational Linguistics: ACL 2025",
    month = jul,
    year = "2025",
    address = "Vienna, Austria",
    publisher = "Association for Computational Linguistics",
    url = "https://aclanthology.org/2025.findings-acl.610/",
    doi = "10.18653/v1/2025.findings-acl.610",
    pages = "11717--11743",
    ISBN = "979-8-89176-256-5"
}

@misc{minimax2026m3,
  title={{MiniMax M3}: Frontier Coding, {1M} Context, Native Multimodality---All in One Model},
  author={{MiniMax}},
  year={2026},
  month={June},
  url={https://www.minimax.io/blog/minimax-m3},
}

@misc{openai2026gpt56,
  title={{GPT-5.6} System Card},
  author={{OpenAI}},
  year={2026},
  month={July},
  url={https://deploymentsafety.openai.com/gpt-5-6}
}

@misc{google2026gemini37flash,
  title={{Gemini 3.7 Flash} Model Card},
  author={{Google DeepMind}},
  year={2026},
  month={August},
  url={https://deepmind.google/models/model-cards/gemini-3-7-flash/}
}

@misc{moonshot2026kimik3,
      title={Kimi {K3}: Open Frontier Intelligence}, 
      author={{Kimi Team} and others},
      year={2026},
      eprint={2607.24653},
      archivePrefix={arXiv},
      primaryClass={cs.CL},
      url={https://arxiv.org/abs/2607.24653}, 
}

@misc{deepseek2026v4,
      title={DeepSeek-{V4}: Towards Highly Efficient Million-Token Context Intelligence}, 
      author={{DeepSeek-AI} and others},
      year={2026},
      eprint={2606.19348},
      archivePrefix={arXiv},
      primaryClass={cs.CL},
      url={https://arxiv.org/abs/2606.19348}, 
}

\clearpage
\appendix

\section*{Appendix}

\section{Experimental Setup and Evaluation Protocol}
\label{app:setup}

To facilitate the reuse and adaptation of \textsc{Pace}, the supplementary materials include a diagnostic SKILL package with workflow instructions, representative diagnostic records, expert judgments, and offline replay scripts, together with PACE-Bench and the full executed prompt templates for the canonical pipeline components.

\subsection{Model and Inference Profiles}
\label{app:constants}

All target-model evaluations were conducted through public model APIs.

\begin{table}[!htbp]
\centering\small
\renewcommand{\arraystretch}{1.15}

\begin{tabular}{>{\raggedright\arraybackslash}p{0.34\linewidth}
                >{\raggedright\arraybackslash}p{0.25\linewidth}
                >{\raggedright\arraybackslash}p{0.23\linewidth}}
\toprule
Role & Model & Reasoning setting \\
\midrule
Target evaluation & Gemini 3.7 Flash & high reasoning \\
Target evaluation & GPT-5.6 Sol & max reasoning effort \\
Target evaluation & Kimi K3 & max reasoning effort \\
Failure analysis and probe generation & MiniMax-M3 & provider default \\
Validation and mechanism attribution & DeepSeek V4 Flash & provider default \\
\bottomrule
\end{tabular}
\caption{Model roles across the diagnostic pipeline.}
\label{tab:profiles}
\end{table}

All calls use a 900-second timeout, and sampling parameters follow the
provider defaults unless otherwise specified.

\subsection{Outcome Adjudication and Repeated Measurement}
\label{app:adjudication}

Each model response is adjudicated as Pass (P), Fail (F), or Unresolved
(U). Deterministic answer checks are used where applicable, and LLM
adjudication is reserved for cases that require semantic or scientific
equivalence judgments. Unresolved outcomes, such as timeout or unparseable
responses, are never recoded as failures. Repeated measurement uses three
evaluation slots; request-level retries may recover transport or parsing
failures within a slot but do not create new observations, and an
unresolved slot may be re-evaluated within the three-slot budget,
with at most two recovery attempts for unresolved outcomes.

The resulting trajectory is classified as stable pass (all P), stable
failure (all F), mixed pass/fail (P and F without U), or unresolved (any
U). Behavioral classification and attribution eligibility serve different
purposes: any trajectory with at least one observed failure is eligible
for mechanism attribution, including unresolved trajectories containing F.

\section{Source Qualification and Difficulty Cards}
\label{app:cards}

\subsection{Source Qualification and Representative Cases}
\label{app:source_audit}

The Source Analyzer assigns each source failure one of five mutually
exclusive decisions: model failure, equivalent answer, reference issue,
ambiguous problem, or unattributable failure. Only valid source failures with a sufficiently supported reasoning
breakdown can produce Difficulty Cards.

\begin{table}[!htbp]
\centering\small
\renewcommand{\arraystretch}{1.15}

\begin{tabular}{>{\raggedright\arraybackslash}p{0.25\linewidth}
                >{\raggedright\arraybackslash}p{0.63\linewidth}}
\toprule
Decision & Interpretation \\
\midrule
Model failure & The source and grading basis are defensible, and at least one response contains a specific and diagnostically reusable scientific error. \\
Equivalent answer & The apparent failure disappears after algebraic, numerical, unit, rounding, or expression-equivalence checks. \\
Reference issue & The reference answer or grading basis is not scientifically correct for the stated problem. \\
Ambiguous problem & Essential information is absent, or equally standard interpretations yield incompatible answers. \\
Unattributable failure & The response is wrong, but the saved evidence does not support a reusable reasoning breakdown. \\
\bottomrule
\end{tabular}
\caption{Source-audit decisions and their operational interpretation.}
\label{tab:source-labels}
\end{table}

Figure~\ref{fig:audit_reasons} groups the detailed Analyzer
decisions and remaining operational outcomes into six mutually exclusive
display categories. The audit distinguishes defects in the evaluation
basis from genuine reasoning errors and from failures for which the
available evidence cannot support a diagnostic target.

The following two cases illustrate representative exclusion decisions
using the relevant problem and response evidence: an answer equivalent
to the reference and an incorrect reference value.

\begin{casebox}{Excluded Failure: Equivalent Answer}
\caseitem{Source problem.}
A conducting sphere of radius $R$ carries charge $Q$. A point charge
$q$ is placed at distance $a>R$ in a dielectric of permittivity
$\varepsilon$. Determine the potential at the location of $q$ using the
image-charge construction.

\caseitem{Model answer.}
$\displaystyle \frac{1}{4\pi\varepsilon}\Bigl[\frac{Q}{a}
- \frac{qR^3}{a^2(a^2-R^2)}\Bigr]$.

\caseitem{Reference.}
$\displaystyle \frac{1}{4\pi\varepsilon}\Bigl[\frac{Q}{a}
+ \frac{qR}{a}\Bigl(\frac{1}{a} - \frac{1}{a-R^2/a}\Bigr)\Bigr]$.

\caseitem{Audit finding.}
The two expressions are algebraically identical, differing only
in their arrangement. The repeated mismatch with the reference
is not a model failure.

\caseitem{Decision.}
Equivalent answer; no Difficulty Card.
\end{casebox}

\begin{casebox}[unbreakable]{Excluded Failure: Reference Issue}
\caseitem{Source problem.}
A soap bubble of radius $1\,\mathrm{cm}$ is at potential $100\,\mathrm{V}$.
Determine its charge $Q$.

\caseitem{Model answer.}
$Q = RV/k \approx 1.11\times 10^{-10}\,\mathrm{C}$.

\caseitem{Reference.}
$Q \approx 1.11\times 10^{-11}\,\mathrm{C}$.

\caseitem{Audit finding.}
An independent calculation confirms the model value. The apparent
failure is caused by an incorrect reference value rather than an error
in the model response.

\caseitem{Decision.}
Reference issue; no Difficulty Card.
\end{casebox}

\subsection{Difficulty Card Representation}
\label{app:card}

A Difficulty Card provides a structured representation of a source-side
reasoning breakdown for independent review and reuse. Its fields cover
source context, the diagnostic target, the physics context, supporting
evidence, and review metadata. Together, these fields connect the
observed error to the scientific reasoning required to resolve it.
Card review is a separate decision with values accept, revise, reject,
or unclear. The reviewed Card serves as a common diagnostic reference
for probe synthesis and subsequent source--target attribution.
During synthesis, an accompanying natural-language failure
summary provides coherent reasoning context alongside the
structured Card. Appendix~\ref{app:diagnostic-ablation}
examines the effects of these representations on probe validity.
The example below shows an accepted Card from the Gemini Atomic source
pool.

\begin{casebox}{Difficulty Card Example}
\caseitem{Source problem.}
The electronic shell of a diatomic molecule consists of three electrons
in the $\sigma$, $\pi$, and $\delta$ orbitals. Determine the possible
spectroscopic terms of the electronic state.

\caseitem{Bottleneck step.}
Combining $\Lambda$ and $S$ into final spectroscopic term symbols.

\caseitem{Model action.}
Lists repeated doublet term symbols arising from distinct spin
couplings and omits the $\Omega$ sublevels.

\caseitem{Correct action.}
List the distinct term symbols---$^2\Pi$, $^4\Pi$, $^2\Phi$,
and $^4\Phi$---and enumerate their allowed
$\Omega = |\Lambda + \Sigma|$ sublevels.

\caseitem{Error mechanism.}
Confusion between spin-coupling multiplicity and the enumeration
of distinct spectroscopic term symbols.

\caseitem{Trigger.}
Molecular term-symbol problems where a single $(\Lambda,S)$ pair admits
multiple spin-coupling states.

\caseitem{Core equations.}
$\Lambda = \bigl|\sum_i \lambda_i\bigr|$;
$\tfrac12 \otimes \tfrac12 \otimes \tfrac12
= \tfrac12 \oplus \tfrac12 \oplus \tfrac32$;
$\Omega = |\Lambda + \Sigma|$.

\caseitem{Misused equations.}
Lists the same doublet term symbol twice within a single
$(\Lambda,S)$ block based on spin-coupling multiplicity.

\caseitem{Supporting runs.}
Three confirmed source failures, all reproducing the same multiplicity
confusion.

\caseitem{Critical reasoning requirements.}
Combine $\Lambda$ and $S$, identify distinct term symbols, and
enumerate the allowed $\Omega$ sublevels.
\end{casebox}

\subsection{Failure Taxonomy}
\label{app:categories}

The taxonomy captures representative error patterns in physics reasoning and was developed with input from physics-domain experts. The failure taxonomy comprises boundary misjudgment, hidden assumption,
knowledge gap, concept representation, formula applicability, convention
sign, approximation simplification, multi-step reasoning, calculation
algebra, unit dimension, instruction interpretation, uncertainty
incomplete, and other. Failure category, strategy alignment, and
source--target mechanism relation are reported as separate variables.
Three boundaries are worth making explicit: formula applicability concerns
whether a relation is valid in the stated regime, whereas a purely
algebraic slip is calculation algebra; approximation simplification
requires an unjustified approximation or truncation, whereas a
regime-selection error may instead be boundary misjudgment; and
uncertainty incomplete is a target-side failure category distinct from the
behavioral U state.

\section{Probe Construction, Validation, and Attribution}
\label{app:probe-attribution}

\subsection{Generation Routes and Strategy Inventory}
\label{app:synthesis}

Each admitted Difficulty Card can produce up to one candidate probe per
synthesis route---an anchor probe with minimal parameter or surface changes, a
strategy-modified probe applying a single strategy, and a
composite-strategy probe applying one or two selected strategies
through a bounded structural or compositional change---and all
candidates pass through the same validation gate, so the number of
retained probes per Card is at most three.
Controlled variation is designed to retain the conditions needed to
investigate the source diagnostic target; recurrence is assessed through
subsequent target evaluation and mechanism attribution. The nine
strategies used for strategy-modified and composite-strategy probes are
listed in Table~\ref{tab:strategies}. These strategies reflect common ways of challenging physical reasoning and were designed in consultation with physics-domain experts. Historical strategy usage informs
selection to encourage coverage and diversity, without optimization
against downstream failure or attribution outcomes.

\begin{casebox}[unbreakable,left=6pt,right=6pt,top=4pt,bottom=4pt]{Card-to-Probe Example}
The Difficulty Card in Appendix~\ref{app:card} is used to generate a
probe along the strategy-modified route with the \textbf{Formula
confusion} strategy.

\caseitem{Generated probe.}
The orbital set $\sigma,\pi,\delta$ is replaced by $\pi,\delta,\phi$,
increasing the number of $\Lambda$ values. The probe asks for the
complete list of spectroscopic terms in $^{2S+1}\Lambda_\Omega$
notation, including all allowed $\Omega$ sublevels.

\caseitem{Validation.}
Passes the structural, numerical, and scientific gates, including the
physics-consistency audit, and is admitted to the benchmark pool.
\end{casebox}

\begin{table}[!htbp]
\centering\small
\renewcommand{\arraystretch}{1.15}

\begin{tabular}{>{\centering\arraybackslash}m{0.28\linewidth}
                >{\raggedright\arraybackslash}m{0.60\linewidth}}
\toprule
Strategy & Intended transformation \\
\midrule
Parameter extrapolation & Push a controlling parameter into a demanding but valid regime. \\[3pt]
Formula confusion & Construct problems where similar formulas have different conditions of validity. \\[3pt]
Boundary stress & Place the decision near a physical regime or applicability boundary. \\[3pt]
Approximation trap & Make a simple approximation locally tempting although an exact or higher-order relation is required. \\[3pt]
Slope/concept swap & Distinguish directional, slope, rate, or representation quantities with similar numerical roles. \\[3pt]
Hidden-condition removal & Weaken an idealizing condition and require the solver to recognize its failure. \\[3pt]
Multi-step decoupling & Preserve a coupled dependency that appears separable across multiple reasoning steps. \\[3pt]
Empirical-formula disambiguation & Distinguish competing empirical relations by configuration and validity conditions. \\[3pt]
Data-conflict rejection & Present inconsistent evidence and test whether the solver rejects a fabricated unique answer. \\
\bottomrule
\end{tabular}
\caption{Strategy inventory.}
\label{tab:strategies}
\end{table}

\subsection{Validation Protocol}
\label{app:validation}

Each candidate passes a multi-stage validation gate before admission to
target evaluation.

\begin{table}[!htbp]
\centering\small
\renewcommand{\arraystretch}{1.2}

\begin{tabularx}{\linewidth}{>{\raggedright\arraybackslash}p{0.19\linewidth}
                              >{\raggedright\arraybackslash}X
                              >{\centering\arraybackslash}p{0.27\linewidth}}
\toprule
Gate & Main checks & Action \\
\midrule
Structural & Schema, required fields, standalone completeness, answer form, leakage. & Pass, bounded repair, or reject. \\
Numerical & Equations, units, arithmetic, rounding, and answer consistency, verified through executable checks. & Pass, bounded repair, or reject. \\
Scientific & Physical validity, unique solvability, semantic consistency, and implementation of the assigned strategy, checked by two complementary review passes. & Accept, bounded repair, or reject. \\
\bottomrule
\end{tabularx}
\caption{Validation gates.}
\label{tab:validation-gates}
\end{table}

The numerical gate is complemented by a deterministic consistency check
that inspects candidate semantics, symbol mapping, and answer conditions
before scientific review, and a deterministic rejection cannot be
overridden by an LLM acceptance. A candidate may receive at most one
bounded repair; a repaired candidate must pass all gates again before
admission, and a candidate that still requires repair or is rejected
after repair is excluded from the benchmark pool. Operational failures
such as API or parsing errors are recorded as \texttt{pending} rather
than as scientific failures.

Bounded repair may correct a locally determined issue such as notation,
rounding, units, or a missing standard assumption; meaningful redesign,
missing indispensable information, multiple valid answers, or failure
to instantiate the intended diagnostic conditions are rejections.

\subsection{Attribution Rubric and Metrics}
\label{app:schema}

For each probe with at least one observed failure, the mechanism judge
reads the source Card, the generated probe, the reference solution, the
complete P/F/U trajectory, and all observed failed traces, and emits one
probe-level relation.

\begin{table}[!htbp]
\centering\small
\renewcommand{\arraystretch}{1.15}

\begin{tabular}{>{\raggedright\arraybackslash}p{0.16\linewidth}
                >{\raggedright\arraybackslash}p{0.72\linewidth}}
\toprule
Relation & Criterion \\
\midrule
\textit{Same} & The source reasoning breakdown recurs across all observed failed traces. \\
\textit{Partial} & At least one failed trace is only partly aligned with the source breakdown, or recurrence varies across failed traces. \\
\textit{Different} & The observed failed traces are better explained by a reasoning breakdown other than the source. \\
\textit{Unclear} & The available trace evidence is insufficient for a defensible attribution. \\
\bottomrule
\end{tabular}
\caption{Probe-level mechanism relations.}
\label{tab:relations}
\end{table}

Pass and unresolved runs provide behavioral context for the joint
judgment of failed traces. Failure occurrence is the fraction of probes with at least one resolved outcome that induce at least one failure, whereas mechanism
recurrence is conditional on an observed failure and reported under two thresholds that use the same set of probes with at least one failure: strict recurrence
counts only \textit{Same} relations, and broad recurrence additionally counts
\textit{Partial} relations.

The example below shows a probe whose target failures do not reproduce
the source mechanism, yielding a \textit{Different} attribution.

\begin{casebox}[unbreakable]{Attribution Example}

\caseitem{Source mechanism.}
For the $^{137}$Ba nuclear transition problem,
the source model incorrectly applies the
$\beta$-decay branching ratio to the given
transition rate.

\caseitem{Target trajectory.}
FFF.

\caseitem{Key trace evidence.}
All three runs treat the given transition rate
as the $\gamma$-photon emission rate, omitting
the normalization factor $1+\alpha_{\mathrm{total}}$
and obtaining $2.63\times10^5$ instead of
$2.35\times10^5\,\mathrm{s}^{-1}$.

\caseitem{Run-level category.}
\texttt{formula\_applicability}.

\caseitem{Probe-level relation.}
\textit{Different}.

\caseitem{Attribution rationale.}
The target failures confuse the total transition
rate with the $\gamma$-photon emission rate,
rather than reproducing the source's erroneous
application of the branching ratio. All three
failures thus support a \textit{Different}
attribution.

\end{casebox}

\subsection{Decision Contracts and Prompt Summary}
\label{app:judge}

Full executed prompt templates for all canonical components are provided
in the \textbf{supplementary package}. The summary below covers the
components most directly affecting source admission, probe construction,
probe validity, and source-relative attribution.

\begin{table}[!htbp]
\centering\small
\renewcommand{\arraystretch}{1.15}

\begin{tabular}{>{\raggedright\arraybackslash}p{0.28\linewidth}
                >{\raggedright\arraybackslash}p{0.60\linewidth}}
\toprule
Component & Role \\
\midrule
Source Analyzer & Source adjudication and Difficulty Card proposal. \\
Card Reviewer & Card acceptance, revision, or rejection. \\
Probe Generator & Controlled probe synthesis guided by the
Difficulty Card and failure summary. \\
Scientific Validation & Two complementary review passes over candidate scientific validity and diagnostic-target alignment. \\
Probe Repairer & Bounded local repair of a candidate probe. \\
Target Evaluation & Target-model response acquisition. \\
Direct Probe Judge & Source-relative probe-level attribution. \\
\bottomrule
\end{tabular}
\caption{Canonical LLM components and their roles.}
\label{tab:prompt-inventory}
\end{table}

\begin{promptbox}{Source Analyzer}
\begin{itemize}[leftmargin=1.2em,itemsep=2pt,topsep=2pt]
\item \textbf{Role.} Audit a scored source failure and decide whether it is diagnostically interpretable and reusable.
\item \textbf{Inputs.} Standalone source problem, reference solution, model runs, and scoring evidence.
\item \textbf{Outputs.} Decision, mechanism hypotheses, and zero to two Difficulty Cards.
\item \textbf{Constraints.} The statement is audited before the reference; missing context is not reconstructed from the reference. A model failure requires one specific and diagnostically reusable error, not recurrence. Repeated final answers alone do not establish a shared mechanism. A hard ambiguity produces no Card. Necessary assumptions and standard conventions are not treated as leakage.
\end{itemize}
\end{promptbox}

\begin{promptbox}{Card Reviewer}
\begin{itemize}[leftmargin=1.2em,itemsep=2pt,topsep=2pt]
\item \textbf{Role.} Independently review a proposed Difficulty Card.
\item \textbf{Inputs.} Proposed Card, supporting failed runs, and any deterministic lint issues.
\item \textbf{Outputs.} Accept, revise, reject, or unclear, with an optional revised Card.
\item \textbf{Constraints.} A non-empty deterministic lint report forbids acceptance. Recurrence is descriptive evidence and is not required for Card eligibility. A hard ambiguity is rejected rather than repaired.
\end{itemize}
\end{promptbox}

\begin{promptbox}{Probe Generator}
\begin{itemize}[leftmargin=1.2em,itemsep=2pt,topsep=2pt]
\item \textbf{Role.} Generate anchor, strategy-modified, or composite-strategy probes from a Difficulty Card.
\item \textbf{Inputs.} Source problem, failure summary, Difficulty Card, strategy inventory, and route assignment.
\item \textbf{Outputs.} One candidate probe with problem, solution, verification code, intended failure mode, and generation metadata.
\item \textbf{Constraints.} The candidate must remain scientifically well posed and preserve the conditions needed to test the diagnostic target identified by the Difficulty Card, while varying only the dimensions permitted by the assigned route. Anchor probes introduce minimal variation; strategy-modified and composite-strategy probes instantiate the assigned strategy operations without adding solution leakage. Verification code computes the reference answer from the stated givens rather than hard-coding it.
\end{itemize}
\end{promptbox}

\begin{promptbox}{Scientific Validation}
\begin{itemize}[leftmargin=1.2em,itemsep=2pt,topsep=2pt]
\item \textbf{Role.} Determine whether a candidate probe is scientifically valid and aligned with the intended diagnostic target. The scientific-validation stage uses two complementary review passes.
\item \textbf{Inputs.} Source problem, Difficulty Card, candidate probe, and deterministic evidence.
\item \textbf{Outputs.} Accept, bounded repair, or reject, with semantic status, precision status, and difficulty-preservation status.
\item \textbf{Ordinary validator.} Checks well-posedness, uniqueness, physical regime, and strategy manifestation; the problem must admit a well-defined target quantity and a defensible reference answer.
\item \textbf{Physics-consistency audit.} Separately checks high-risk physical contradictions, including coordinate and vector consistency, quantity semantics, regime assumptions, and answer-to-statement consistency.
\item \textbf{Constraints.} Diagnostic-target alignment requires that the candidate retain the observable conditions needed to test the Card-defined weakness and avoid declared leakage risks.
\end{itemize}
\end{promptbox}

\begin{promptbox}[unbreakable]{Probe Repairer}
\begin{itemize}[leftmargin=1.2em,itemsep=2pt,topsep=2pt]
\item \textbf{Role.} Perform one bounded repair after an approved validation issue.
\item \textbf{Inputs.} Candidate probe with its associated Difficulty Card and source information, validation evidence, and approved repair instructions.
\item \textbf{Outputs.} Repaired candidate content, or a repair-impossible decision.
\item \textbf{Constraints.} Repair is limited to local issues such as rounding, units, a missing standard assumption, or a local code or answer correction; redesign-level issues are returned as repair-impossible. The original diagnostic target and its triggering conditions must be preserved.
\end{itemize}
\end{promptbox}

\begin{promptbox}{Target Evaluation}
\begin{itemize}[leftmargin=1.2em,itemsep=2pt,topsep=2pt]
\item \textbf{Role.} Obtain a target-model response for source problems and admitted probes.
\item \textbf{Inputs.} Problem text.
\item \textbf{Outputs.} A boxed final answer with a concise derivation.
\item \textbf{Constraints.} Responses provide a concise derivation and a boxed final answer, without unnecessary alternative solution paths.
\end{itemize}
\end{promptbox}

\begin{promptbox}{Direct Probe Judge}
\begin{itemize}[leftmargin=1.2em,itemsep=2pt,topsep=2pt]
\item \textbf{Role.} Assign a probe-level mechanism relation between the source Card and the observed failed traces of a probe.
\item \textbf{Inputs.} Source Card mechanism, generated probe, reference solution, complete P/F/U trajectory, and all observed failed traces.
\item \textbf{Outputs.} One probe-level relation, a rationale, and per-run notes.
\item \textbf{Constraints.} \textit{Same} requires consistent support for the source breakdown across the available failed traces. \textit{Partial} captures incomplete or non-uniform reproduction across failed traces. \textit{Different} is used when the observed failures are better explained by another breakdown, and \textit{Unclear} when the available failed-trace evidence is insufficient for a defensible probe-level attribution. Pass and unresolved runs are retained as behavioral context but are not themselves mechanism judgments. Every supplied failed run is listed in the output so that the judge's coverage of the failure set can be checked.
\end{itemize}
\end{promptbox}

\section{Extended Evidence}
\label{app:extended}

\subsection{Broad Cross-Model Recurrence}
\label{app:broad_recurrence}

Table~\ref{tab:transfer} in the main text reports failure occurrence and
strict recurrence. Broad recurrence, which additionally counts \textit{Partial}
attributions, is reported in Table~\ref{tab:broad-recurrence}
for the same nine Atomic source--target pairs.

\begin{table}[!htbp]
\centering\small
\renewcommand{\arraystretch}{1.15}
\setlength{\tabcolsep}{4pt}
\begin{tabular*}{0.65\linewidth}{@{\extracolsep{\fill}}lccc@{}}
\toprule
Source model & \multicolumn{3}{c}{Target model} \\
\cmidrule(lr){2-4}
 & \textbf{GPT} & \textbf{Gemini} & \textbf{Kimi} \\
\midrule
GPT    & 78.4 & 75.0 & 73.1 \\
Gemini & 59.3 & 78.9 & 63.0 \\
Kimi   & 69.6 & 77.1 & 72.4 \\
\bottomrule
\end{tabular*}
\caption{Broad cross-model mechanism recurrence. Each cell is the
percentage of observed-F probes with a \textit{Same} or \textit{Partial} relation.}
\label{tab:broad-recurrence}
\end{table}

\begin{figure}[!htbp]
\centering
\includegraphics[width=0.60\textwidth]{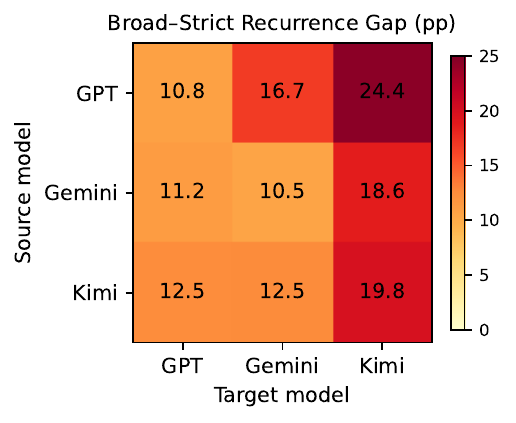}
\caption{
Increase from strict to broad mechanism recurrence (percentage points) on
the Atomic cross-model probe pool. Each cell reports the contribution of
\textit{Partial} attributions, computed as broad recurrence minus strict recurrence
for the corresponding source--target route.
}
\label{fig:partial-rate}
\end{figure}

The gap between broad and strict recurrence is the share of observed-F
probes attributed as \textit{Partial}. Figure~\ref{fig:partial-rate} shows that
this gap is non-uniform across source--target pairs, ranging from 10.5 to
24.4 percentage points. The largest increase appears on
GPT\,$\to$\,Kimi (24.4\,pp), followed by Kimi\,$\to$\,Kimi (19.8\,pp) and
Gemini\,$\to$\,Kimi (18.6\,pp). Partial recurrence therefore contributes substantially to the overall
recurrence evidence on several routes, especially those targeting Kimi.
The difference between strict and broad recurrence helps characterize
whether a model reproduces a source weakness fully or only in part.

\subsection{Category Alignment and Mechanism Recurrence}
\label{app:category_crosstab}

Section~\ref{sec:error_categories} compares run-level category alignment
against probe-level mechanism attribution. Table~\ref{tab:category-crosstab}
reports the joint distribution over the 649 Atomic observed-F probe--target
observations, where each cell counts instances by whether all observed failed
runs align with the source category and by the probe-level relation
assigned by the mechanism judge.

For Figure~\ref{fig:mechanism_profiles}, the observation counts for GPT, Gemini, and Kimi are 54, 57, and 64 for formula applicability; 49, 51, and 61 for concept and representation; and 8, 13, and 16 for calculation errors, respectively. Percentages are rounded independently.

\begin{table}[!htbp]
\centering\small
\renewcommand{\arraystretch}{1.15}
\setlength{\tabcolsep}{4pt}
\begin{tabular*}{0.75\linewidth}{@{\extracolsep{\fill}}lrrrr@{}}
\toprule
\textbf{Relation} & \textbf{All aligned} & \textbf{Mixed} & \textbf{None aligned} & \textbf{Total} \\
\midrule
\textit{Same}      & 344 &   0 &  22 & 366 \\
\textit{Partial}   &  46 &  41 &  12 &  99 \\
\textit{Different} &  61 &   6 & 117 & 184 \\
\midrule
Total     & 451 &  47 & 151 & 649 \\
\bottomrule
\end{tabular*}
\caption{Joint distribution of category alignment and probe-level
mechanism relation over 649 Atomic observed-F probe--target observations.}
\label{tab:category-crosstab}
\end{table}

Among the 451 probe--target observations whose
failed runs all align with the source category,
107 (23.7\%) are not attributed as \textit{Same}, while
22 observations attributed as \textit{Same} have no
category-aligned failed run.
No Atomic failed probe--target observation in this analysis received
an \textit{Unclear} attribution. Category alignment can overstate exact
recurrence while overlooking genuine mechanism recurrence in other
observations. The two cases below show how category
alignment and mechanism attribution can diverge.

\begin{casebox}{Category-Aligned but Mechanism-Different}
\caseitem{Source mechanism.}
The source Card concerns omission of the wiggler
contribution $A_u$ from the total vector potential
used to derive the magnetic field
$B=\nabla\times A$ when evaluating $\beta\times B$.

\caseitem{Target trajectory.}
FFF.

\caseitem{Run-level category.}
All three failed runs are labeled \texttt{multi\_step\_reasoning},
matching the source-level category.

\caseitem{Key trace evidence.}
All three runs correctly include $A_u$ in the total vector potential,
handling the source bottleneck. They then fail by deriving a transverse
$\beta_x$ from canonical momentum conservation, producing an extra
$z$-component in $\beta\times B$.

\caseitem{Probe-level relation.}
\textit{Different}.

\caseitem{Attribution rationale.}
Source and target share the same broad reasoning category but fail
at different physical steps, showing that category agreement does
not imply mechanism recurrence.
\end{casebox}

\begin{casebox}{Partial Attribution at the Category Boundary}
\caseitem{Source mechanism.}
The source model takes an algebraic shortcut by rearranging the
geometric identity $V=(4\pi/3)r_0^3A$ into $A=3V/(4\pi r_0^3)$,
bypassing the Fermi-gas phase-space calculation.

\caseitem{Target trajectory.}
FFF.

\caseitem{Run-level category.}
All three failed runs are labeled \texttt{formula\_applicability},
matching the source-level category.

\caseitem{Key trace evidence.}
Runs 1 and 2 reproduce the source algebraic shortcut. Run 3 instead
writes the correct phase-space density-of-states relation but concludes
that $A$ is arbitrary and does not provide the requested expression in
terms of $V$, $p_F$, and $h$.

\caseitem{Probe-level relation.}
\textit{Partial}.

\caseitem{Attribution rationale.}
All three runs share the same broad run-level category, but only two
directly reproduce the source mechanism. The third is why the aggregate
probe-level relation is \textit{Partial} rather than \textit{Same},
showing that a broad category label does not by itself establish
mechanism recurrence.
\end{casebox}

\subsection{Behavioral Stability and Mechanism Recurrence}
\label{app:target_stability}

Complementing the Atomic analysis in Section~\ref{sec:recurrence},
we examine mechanism recurrence among behaviorally stable Gemini
self-route probes across three physics domains. Table~\ref{tab:target-stability}
reports descriptive within-domain rates, using FFF probes (failure on
all three evaluations) as the denominator.

\begin{table}[!htbp]
\centering\small
\renewcommand{\arraystretch}{1.15}
\setlength{\tabcolsep}{4pt}
\begin{tabular*}{0.75\linewidth}{@{\extracolsep{\fill}}lrrrr@{}}
\toprule
\textbf{Domain} & \textbf{FFF probes} & \textbf{\textit{Same}} & \textbf{\textit{Partial}} & \textbf{\textit{Different}} \\
\midrule
Electromagnetism       & 15 & 86.7 &  6.7 &  6.7 \\
Statistical Mechanics  & 29 & 82.8 &  3.4 & 13.8 \\
Atomic Physics         & 73 & 71.2 &  8.2 & 20.5 \\
\midrule
Overall                & 117 & 76.1 & 6.8 & 17.1 \\
\bottomrule
\end{tabular*}
\caption{Mechanism relation among FFF probes on the Gemini self-route, by
domain. Percentages are computed within each row.}
\label{tab:target-stability}
\end{table}

Overall, 28 of 117 behaviorally stable probes (23.9\%) are \textit{Partial} or
\textit{Different}. Thus, the distinction between stable failure and strict
mechanism recurrence also appears in the cross-domain evaluation.
The domain-level results characterize recurrence
patterns across the sampled probes.

\subsection{Matched Comparison of Probe Generation Routes}
\label{app:matched_routes}

To compare probe forms for the same diagnostic target, we retain Cards with admitted probes in all three generation routes. The matched subset comprises 136 Cards across five self-route experimental conditions: electromagnetism (6), statistical mechanics (18), and atomic physics with Gemini (39), GPT (35), and Kimi (38). This yields 408 probes, with 136 per route. To characterize textual variation, we compute cosine similarity between term frequency--inverse document frequency (TF-IDF) representations of each source problem and its probe, fitting the IDF weights on the matched corpus. Table~\ref{tab:matched_routes} reports equally weighted averages across the five conditions for all metrics. Fitting on the full pool of 480 self-route probes instead yields nearly identical similarity estimates. Occurrence and recurrence use the definitions in Section~\ref{sec:attribution}. The comparison controls Card identity across the three predefined
generation routes, with composite-strategy probes encompassing different strategy compositions.

\begin{table}[!htbp]
\centering
\small
\renewcommand{\arraystretch}{1.15}
\setlength{\tabcolsep}{4pt}
\begin{tabular*}{0.75\linewidth}{@{\extracolsep{\fill}}lrrrr@{}}
\toprule
\textbf{Route} & \textbf{TF-IDF} & \textbf{Occ.} & \textbf{Strict} & \textbf{Broad} \\
\midrule
Anchor & 0.704 & 76.7 & 74.2 & 88.0 \\
Strategy-modified & 0.599 & 59.2 & 72.3 & 84.0 \\
Composite-strategy & 0.598 & 54.4 & 61.1 & 78.3 \\
\bottomrule
\end{tabular*}
\caption{Matched-Card comparison of probe generation routes. TF-IDF denotes cosine similarity; other metrics are percentages.}
\label{tab:matched_routes}
\end{table}

Anchor probes retain greater lexical similarity to their source problems, consistent with their minimal transformations. Yet strategy-modified probes exhibit similar strict recurrence despite lower lexical similarity. Strategy-modified and composite-strategy probes also exhibit nearly identical lexical similarity (0.599 vs. 0.598), but differ in strict recurrence (72.3\% vs. 61.1\%). These route-level patterns suggest that lexical similarity alone provides an incomplete account of mechanism preservation under controlled problem variation.

\subsection{External PHYSICS Validation}
\label{app:external}

The external PHYSICS validation reported in
Section~\ref{sec:external} uses the text-only subset. On
Gemini 3.7 Flash, 48 of the 65 validated probes induce at least one
observed failure. Among these observed-F probes, 34 are attributed as
\textit{Same}, 4 as \textit{Partial}, and 10 as \textit{Different}. Strict recurrence is therefore
$34/48 = 70.8\%$, and broad recurrence is $(34+4)/48 = 79.2\%$.

\subsection{Statistical Uncertainty of Key Findings}
\label{app:bootstrap}

To assess the statistical robustness of our key
findings, we estimate 95\% confidence intervals
using cluster bootstrap with original source
problems as the sampling units, preserving
dependencies among associated Cards, probes,
and target observations. We use 10,000 resamples
with a fixed random seed (42). The overall Atomic
analysis includes 93 source-problem clusters.
For the GPT-derived probe pool, we jointly
resample 44 source-problem clusters across GPT
and Kimi to estimate paired differences.
All intervals are computed using the percentile
method without multiple-comparison adjustment.

\begin{table}[!htbp]
\centering
\small
\renewcommand{\arraystretch}{1.15}
\setlength{\tabcolsep}{4pt}
\begin{tabular*}{0.75\linewidth}{@{\extracolsep{\fill}}lrr@{}}
\toprule
\textbf{Metric} & \textbf{Estimate} & \textbf{95\% CI} \\
\midrule
Strict recurrence & 56.4 & [49.1, 63.5] \\
Broad recurrence & 71.6 & [65.8, 77.1] \\
Non-Same under full
  & & \\
\quad category alignment & 23.7 & [18.1, 29.9] \\
\midrule
\multicolumn{3}{l}{\textit{GPT-derived probes: GPT minus Kimi}} \\
Failure occurrence & $-0.1$ & [$-10.3$, 10.0] \\
Strict recurrence & 18.9 & [3.9, 33.3] \\
\bottomrule
\end{tabular*}
\caption{Cluster-bootstrap confidence intervals
for key Atomic findings. Rates are percentages
and differences are percentage points.}
\label{tab:bootstrap}
\end{table}

As shown in Table~\ref{tab:bootstrap}, incomplete
recurrence remains substantial even when accounting
for source-problem sampling variability, including
cases with full error-category alignment.
On GPT-derived probes, GPT and Kimi exhibit a
statistically significant difference in strict
recurrence, despite no significant difference in
failure occurrence. These results further demonstrate
that similar failure rates can conceal differences
in the underlying reasoning errors.

\subsection{Paired Analysis of Common Failures}
\label{app:paired_failures}

Among the 122 GPT-derived probes, 59 exhibit
observed failures in both GPT and Kimi.
On this subset, strict recurrence is 64.4\%
vs.\ 54.2\% (difference: 10.2 pp;
95\% CI: $[-4.5, 24.6]$), while broad
recurrence is 72.9\% vs.\ 79.7\%
(difference: $-6.8$ pp;
95\% CI: $[-21.5, 8.1]$).
Intervals are estimated using paired
source-problem-cluster bootstrap resampling.
Table~\ref{tab:paired_failures} shows that
recurrence labels differ on 25 probes (42.4\%).
Restricting the comparison to common failures
narrows the strict recurrence gap, while substantial
probe-level differences remain.
\begin{table}[!htbp]
\centering
\small
\renewcommand{\arraystretch}{1.15}
\setlength{\tabcolsep}{4pt}
\begin{tabular*}{0.70\linewidth}{@{\extracolsep{\fill}}lrrrr@{}}
\toprule
 & \multicolumn{3}{c}{Kimi} & \\
\cmidrule(lr){2-4}
\textbf{GPT} & \textbf{Same} & \textbf{Partial} & \textbf{Different} & \textbf{Total} \\
\midrule
Same      & 27 & 6 & 5 & 38 \\
Partial   & 3  & 1 & 1 & 5 \\
Different & 2  & 8 & 6 & 16 \\
\midrule
Total     & 32 & 15 & 12 & 59 \\
\bottomrule
\end{tabular*}
\caption{Mechanism recurrence labels on 59
GPT-derived probes failed by both GPT and Kimi.}
\label{tab:paired_failures}
\end{table}

\section{Diagnostic Reliability and Robustness}
\label{app:human}

This appendix provides complementary assessments of
diagnostic reliability, robustness, and component
functionality. It supplements the results reported in
Section~\ref{sec:human_audit} with human-audit protocols,
inter-reviewer agreement statistics, and representative
boundary cases. Independent blinded assessment and
sensitivity analyses further examine source-relative
attribution, while generator-input ablation and quality
control analyses characterize the roles of diagnostic
information, Card review, and probe validation.

\subsection{Sampling and Rating Protocol}
\label{app:human-sampling}

Each of the six audit stages was sampled independently with 50 units,
drawn from five non-external conditions (Gemini--Electromagnetism,
Gemini--Statistical Mechanics, Gemini--Atomic, GPT--Atomic, and
Kimi--Atomic) at ten units per condition. Sampling used a fixed random
seed and sampling without replacement from the eligible population. Reviewers had access to the system evidence, including the
source problem, generated probe, target trajectory, and
automated judgment. The end-to-end sample is a separate cross-stage check
rather than the product of stage-level rates.

Four reviewers with physics backgrounds independently rated each unit
using the three levels defined in Section~\ref{sec:human_audit}. The
audit comprises 300 units and 1{,}200 reviewer ratings.
Table~\ref{tab:human_audit} summarizes the distribution of ratings at each stage.

\begin{table}[!htbp]
    \centering
    \small
    \renewcommand{\arraystretch}{1.15}
\setlength{\tabcolsep}{4pt}
\begin{tabular*}{0.80\linewidth}{@{\extracolsep{\fill}}lcccc@{}}
\toprule
    \textbf{Stage} & \textbf{Full} & \textbf{Caveats} & \textbf{Supported} & \textbf{Invalid} \\
    \midrule
    Source audit        & 93.5 &  6.0 & 99.5 & 0.5 \\
    Card abstraction       & 93.0 &  5.5 & 98.5 & 1.5 \\
    Probe synthesis        & 92.5 &  7.0 & 99.5 & 0.5 \\
    Run-level diagnosis    & 81.5 & 11.5 & 93.0 & 7.0 \\
    Mechanism attribution & 89.5 &  5.5 & 95.0 & 5.0 \\
    End-to-end chain       & 84.0 & 11.0 & 95.0 & 5.0 \\
    \bottomrule
    \end{tabular*}
\caption{
    Human audit across six stages, with 200 ratings per stage. Supported judgments include fully supported cases and those with minor caveats. All values are percentages.
    }
    \label{tab:human_audit}
\end{table}

\subsection{Agreement and Disagreement}
\label{app:human-agreement}

Table~\ref{tab:human-ratings} reports Fleiss $\kappa$ together with two
raw agreement measures per stage: the proportion of units on which all
four reviewers assigned the same rating, and the proportion on which at
least three of four reviewers agreed. Stage names match the corresponding
rows of Table~\ref{tab:human_audit}.

\begin{table}[!htbp]
\centering\small
\renewcommand{\arraystretch}{1.15}
\setlength{\tabcolsep}{4pt}
\begin{tabular*}{0.80\linewidth}{@{\extracolsep{\fill}}lccc@{}}
\toprule
\textbf{Stage} & \textbf{Fleiss $\kappa$} & \textbf{4/4 agree} & \textbf{$\geq 3/4$ agree} \\
\midrule
Source audit        & 0.290 & 84.0\% & 96.0\% \\
Card abstraction       & 0.419 & 86.0\% & 96.0\% \\
Probe synthesis        & 0.235 & 80.0\% & 96.0\% \\
Run-level diagnosis    & 0.486 & 70.0\% & 92.0\% \\
Mechanism attribution  & 0.535 & 84.0\% & 94.0\% \\
End-to-end chain       & 0.309 & 66.0\% & 86.0\% \\
\bottomrule
\end{tabular*}
\caption{Inter-reviewer agreement per audit stage.}
\label{tab:human-ratings}
\end{table}

Fleiss $\kappa$ is sensitive to category prevalence and can be reduced
when ratings are strongly concentrated in one category. Across the
1{,}200 individual reviewer ratings, 89\% are fully supported and only
3.25\% are invalidating, so raw and chance-corrected agreement can diverge. Reporting both measures captures observed reviewer concordance and
chance-corrected agreement. Mechanism attribution shows the highest
$\kappa$ (0.535), while stages with highly concentrated ratings show
lower chance-corrected agreement. Inspection of disagreement cases
suggests that reviewer differences are concentrated around boundary judgments,
including implicit physical assumptions, co-occurring errors, and
\textit{Partial} versus \textit{Different} distinctions. Representative cases for two of
these patterns are provided below, and the \textit{Partial} versus \textit{Different}
boundary is illustrated in Appendix~\ref{app:category_crosstab}.

\subsection{Representative Boundary Cases}
\label{app:human-cases}

The two cases below illustrate representative disagreement patterns
identified in Section~\ref{sec:human_audit}. Each case reports the
system judgment, the distribution of reviewer ratings, and the nature of
the disagreement. These cases illustrate how shared scientific context
and co-occurring errors can affect diagnostic judgments.

\begin{casebox}[unbreakable]{Boundary Case 1: Different Attribution under a Shared Convention}
\textbf{Stage.} Mechanism attribution.

\textbf{System judgment.} \textit{Different}, based on the target using
a full relativistic momentum and a consistent mass convention instead
of the source's half-momentum convention.

\textbf{Key trace evidence.} All three target runs use the full
relativistic momentum and preserve the mass convention, avoiding the
source's half-momentum error while failing at a later step.

\textbf{Reviewer ratings.} Three reviewers rated the judgment
\emph{fully supported}; one rated it \emph{minor caveats}, noting that
the shared physical setting leaves the attribution boundary less sharp.

\textbf{Disagreement.} Whether a target failure under the same physical
setting but at a different downstream step should be attributed as
\textit{Different} or only \textit{Partial} with respect to the source
mechanism.

\textbf{Pattern.} Shared physical setting but a different downstream
reasoning failure.
\end{casebox}

\begin{casebox}[unbreakable]{Boundary Case 2: Co-occurring Reasoning Errors}
\textbf{Stage.} Run-level diagnosis.

\textbf{System judgment.} The earliest decisive error assigned to a
single failure category.

\textbf{Key trace evidence.} In each failed run, multiple errors
co-occur within one trajectory; two reviewers identified a different
earlier step as the more decisive cause.

\textbf{Reviewer ratings.} Two reviewers rated the judgment \emph{fully
supported}; two rated it \emph{minor caveats}.

\textbf{Disagreement.} Whether the assigned category identifies the
earliest outcome-changing error when several errors co-occur within one
trajectory.

\textbf{Pattern.} Multiple co-occurring errors with an ambiguous earliest
critical step.
\end{casebox}

\subsection{Independent Blinded Attribution Audit}
\label{app:blinded_audit}

We independently evaluated 76 failed probe--target observations
sampled from 758 eligible attribution records across Atomic Physics (649), Electromagnetism (21), Statistical Mechanics (40),
and external PHYSICS (48). Stratified sampling with a fixed
random seed and coverage constraints yielded 61 Atomic
observations and five from each remaining collection.
The sample contained 43 \textit{Same}, 12 \textit{Partial}, and 21 \textit{Different}
automated labels.

Three physics-background experts independently examined
the source problems and references, source-model failure
traces, validated probes and their reference solutions,
and all three target responses in their original order.
They were blinded to \textsc{Pace}'s Difficulty Cards,
automated attribution labels, and rationales.
Experts assigned \textit{Same}, \textit{Partial}, \textit{Different}, or \textit{Problematic};
the latter indicates that ambiguity, answer equivalence,
or insufficient evidence prevents reliable attribution.

All three experts agreed on 67/76 cases (88.2\%;
Fleiss' $\kappa=0.850$). Expert-majority judgments agreed
with \textsc{Pace} on 62/76 cases (81.6\%;
Cohen's $\kappa=0.665$;
Table~\ref{tab:expert_confusion}). Both agreement statistics
include \textit{Problematic} as a fourth category; three cases
received \textit{Problematic} expert-majority judgments.
Among the remaining 73 cases with valid mechanism labels
on both sides, 11 showed attribution disagreements,
mostly involving cases judged \textit{Same} by experts but \textit{Partial}
or \textit{Different} by the automated judge. Case-level examination
suggests that some differences reflect how narrowly
the source reasoning breakdown is characterized.

The blinded audit also supports the distinction between
category agreement and mechanism recurrence. Among 46
Atomic observations whose failed runs were fully aligned
with the source category under the frozen automated taxonomy,
expert-majority judgments classified 8 (17.4\%) as non-\textit{Same}.
Thus, category alignment does not guarantee recurrence
of the specific source reasoning breakdown, even under
independent expert assessment.

\begin{table}[!htbp]
\centering
\small
\renewcommand{\arraystretch}{1.15}
\setlength{\tabcolsep}{4pt}
\begin{tabular*}{0.70\linewidth}{@{\extracolsep{\fill}}lrrrr@{}}
\toprule
 & \multicolumn{4}{c}{Expert majority} \\
\cmidrule(lr){2-5}
\textbf{PACE} & \textbf{Same} & \textbf{Partial} & \textbf{Different} & \textbf{Prob.} \\
\midrule
Same      & 41 & 1 & 0  & 1 \\
Partial   & 7  & 5 & 0  & 0 \\
Different & 3  & 0 & 16 & 2 \\
\bottomrule
\end{tabular*}
\caption{Automated attribution and expert majority
judgments across 76 blinded audit cases.
Prob. denotes Problematic.}
\label{tab:expert_confusion}
\end{table}

\subsection{Attribution Sensitivity Analysis}
\label{app:sensitivity}

We evaluate attribution sensitivity on the same 649 Atomic
failed probe--target observations, holding source problems,
probes, target responses, and the attribution rubric fixed.
Judge sensitivity replaces the original DeepSeek V4 Flash
judge with GLM-5.3-Flash or Qwen3.8-Flash. Card sensitivity
retains DeepSeek while replacing the original Difficulty
Card with a deterministic compact representation that
consolidates descriptive fields, or a prose representation
that reorganizes the same mechanism information into
continuous text. No probes are regenerated or reevaluated.

\begin{table}[!htbp]
\centering
\small

\renewcommand{\arraystretch}{1.15}
\setlength{\tabcolsep}{4pt}
\begin{tabular*}{0.70\linewidth}{@{\extracolsep{\fill}}lccc@{}}
\toprule
\textbf{Configuration} & \textbf{Strict} & \textbf{Broad} & \textbf{Agreement} \\
\midrule
DeepSeek (Original) & 56.4 & 71.6 & -- \\
GLM Judge           & 57.6 & 74.4 & 83.2 \\
Qwen Judge          & 59.3 & 75.2 & 83.2 \\
\midrule
Compact Card        & 60.9 & 73.7 & 88.0 \\
Prose Card          & 58.7 & 72.6 & 90.0 \\
\bottomrule
\end{tabular*}
\caption{Attribution sensitivity on 649 fixed Atomic
observations. Agreement denotes exact label agreement
with the original DeepSeek/Card configuration.
All values are percentages.}
\label{tab:attribution-sensitivity}
\end{table}

Strict recurrence counts \textit{Same}, while broad recurrence
counts \textit{Same} and \textit{Partial}, both over the full denominator
of 649 observations. The GLM configuration produced two
\textit{Unclear} cases, counted in neither numerator but retained
in the denominator.

Across configurations, strict recurrence varies from
56.4\% to 60.9\%, broad recurrence from 71.6\% to 75.2\%,
and exact label agreement with the original configuration
from 83.2\% to 90.0\%. The main aggregate findings
remain stable under these judge and Card variations.

\subsection{Effect of Diagnostic Information on Probe Validity}
\label{app:diagnostic-ablation}

To examine the role of explicit source-failure information
in probe synthesis, we randomly sample 10 reviewed
Difficulty Cards from each of the three atomic-physics
source-model pools (Gemini, GPT, and Kimi), independently
of the original probe validation outcomes. Each Card
contributes one generation task per route, yielding
90 matched generation tasks per configuration.

We use the original final validation results as a historical
baseline and conduct three additional ablations, removing
the Difficulty Card, the failure summary, or both from the
generator input. The source problems, generation routes,
strategy and experience guidance are retained. The reviewed
Cards remain available to the validator and repairer.
We compare final validation pass rates after the validation
and bounded-repair process. The analysis focuses on probe validity prior to target evaluation.

\begin{table}[!htbp]
\centering
\small
\renewcommand{\arraystretch}{1.15}
\setlength{\tabcolsep}{4pt}
\begin{tabular*}{0.70\linewidth}{@{\extracolsep{\fill}}lccr@{}}
\toprule
\textbf{Configuration} & \textbf{Card} & \textbf{Summary} & \textbf{Validated} \\
\midrule
Original     & \yes & \yes & 81/90  \\
Card-only    & \yes & \no  & 82/90  \\
Summary-only & \no  & \yes & 82/90  \\
Neither      & \no  & \no  & 50/90  \\
\bottomrule
\end{tabular*}
\caption{Probe validation under four generator-input
configurations across 90 matched generation tasks.}
\label{tab:diagnostic-ablation}
\end{table}

As shown in Table~\ref{tab:diagnostic-ablation},
retaining either representation yields a validation pass
rate of 91.1\%, comparable to the historical baseline
(90.0\%), whereas removing both reduces the rate to 55.6\%.
These results highlight the value of explicit source-failure
information beyond source problems and general generation
guidance. The two representations show functional overlap
in supporting probe validity, while the Difficulty Card
additionally provides a structured, reviewed diagnostic
reference across synthesis, validation, and subsequent
mechanism attribution.

\subsection{Quality Control Analysis}
\label{app:quality_control}

Table~\ref{tab:quality_control} summarizes quality
control decisions across the three Gemini
cross-domain settings. Among the 99 Cards reviewed,
13.1\% required revision or were rejected. Across
275 generated probes, 14.2\% were excluded through
structural, numerical, and scientific checks.

\begin{table}[!htbp]
\centering
\small
\renewcommand{\arraystretch}{1.15}
\setlength{\tabcolsep}{4pt}
\begin{tabular*}{0.70\linewidth}{@{\extracolsep{\fill}}lrr@{}}
\toprule
\textbf{Stage / Decision} & \textbf{Count} & \textbf{Excluded} \\
\midrule
\textbf{Card Review} & 99 & -- \\
\quad Accept & 86 & -- \\
\quad Revise & 10 & -- \\
\quad Reject & 3 & 3 \\
\quad Final diagnostic seeds & 94 & -- \\
\midrule
\textbf{Probe Validation} & & \\
\quad Generated candidates & 275 & -- \\
\quad Structural checks & 255 & 20 \\
\quad Numerical checks & 244 & 11 \\
\quad Initial scientific validation & 243 & 1 \\
\quad Subsequent scientific review & 236 & 7 \\
\bottomrule
\end{tabular*}
\caption{Quality control statistics across the three
Gemini cross-domain settings. For probe validation,
Count denotes the number of candidates remaining
after each stage. Eight of the ten revised Cards
were ultimately retained.}
\label{tab:quality_control}
\end{table}

Identifying a genuine reasoning error does not
necessarily yield a suitable diagnostic representation.
Of the ten Cards requiring revision, eight were
ultimately retained. These review outcomes highlight
the importance of characterizing reasoning errors
in a form that supports meaningful problem variation
and subsequent diagnosis.

At the probe level, structural and numerical checks
account for 31 of the 39 candidate exclusions,
while scientific review identifies eight additional
invalid candidates. These results demonstrate the
complementary roles of executable checks and
scientific review in establishing probe validity.

The distinct functions of these components motivate
different evaluation approaches. The generator-input
ablation examines the contribution of diagnostic
information under a fixed validation protocol,
whereas quality control analysis examines how
review and validation decisions shape the admitted
diagnostic seeds and probes. Removing validation
gates changes the scientific admission criteria
and thus the basis for downstream evaluation.
Together with matched-route comparisons and
attribution reliability analyses, these results
characterize the roles of the major \textsc{Pace} components
in diagnostic construction and evaluation.

\end{document}